\documentclass[journal]{IEEEtran}
\usepackage{amsmath,amsfonts,amssymb}
\usepackage{algorithmic}
\usepackage{algorithm}
\usepackage{array}
\usepackage[caption=false,font=normalsize,labelfont=sf,textfont=sf]{subfig}
\usepackage{textcomp}
\usepackage{stfloats}
\usepackage{url}
\usepackage{verbatim}
\usepackage{graphicx}
\usepackage{cite}
\usepackage[table]{xcolor}
\usepackage{booktabs}
\usepackage{multirow}
\usepackage[colorlinks=true]{hyperref}

\definecolor{revisionred}{RGB}{200,0,0}

\hypersetup{
    colorlinks=true,
    citecolor=blue,
    linkcolor=blue,
}

\newcommand{\best}[1]{\textcolor{red}{#1}}
\newcommand{\second}[1]{\textcolor{blue}{#1}}

\begin{document}

\title{HGS-Former: Hodge-Filtered Simplicial Reasoning and 2D Gaussian Splatting for Single-Image Deraining}

\author{Yuhan~Chen,
        Wenxuan~Yu,
        Kunyang~Huang,
        Guofa~Li,~\IEEEmembership{Senior Member,~IEEE},
        and Wenbo~Chu,~\IEEEmembership{Senior~Member,~IEEE}

\thanks{This work was supported by the National Natural Science Foundation of China under Grant 52672529 and 52372377, and the Young Beijing Scholars Program under Grant 2024-069. (\textit{Corresponding author: Wenbo Chu.})}%
\thanks{Yuhan~Chen, Wenxuan~Yu, and Guofa~Li are with the College of Mechanical and Vehicle Engineering, Chongqing University, Chongqing 400044, China (e-mail: 20240701028@stu.cqu.edu.cn; wenxuanyu@cqu.edu.cn; liguofa@cqu.edu.cn).}%
\thanks{Kunyang~Huang is with the Department of Electrical and Computer Engineering, Carnegie Mellon University, Moffett Field, CA 94035, USA (e-mail: kunyangh@andrew.cmu.edu).}%
\thanks{Wenbo~Chu is with the Western China Science City Innovation Center of Intelligent and Connected Vehicles (Chongqing) Co., Ltd., Chongqing 401329, China; the National Innovation Center of Intelligent and Connected Vehicles, Beijing 100176, China; the Engineering Research Center of Mechanical Testing Tech. and Equip. Ministry of Education, Chongqing University of Technology, Chongqing 400054, China (e-mail: chuwenbo@wicv.cn).}}

\markboth{IEEE TRANSACTIONS ON CIRCUITS AND SYSTEMS FOR VIDEO TECHNOLOGY}%
{Chen \MakeLowercase{\textit{et al.}}: Hodge-Filtered Simplicial Reasoning and 2D Gaussian Splatting for Single-Image Deraining}

\maketitle

\begin{abstract}
Single-image deraining aims to remove rain streaks of varying shapes and orientations while preserving scene textures and structural details. However, existing methods rely primarily on implicit feature representations and often struggle to capture both the geometric characteristics of rain streaks and their higher-order spatial dependencies. To address this challenge, we propose HGS-Former, a single-image deraining framework that integrates Hodge-filtered simplicial complex reasoning with two-dimensional (2D) Gaussian splatting. Specifically, multi-scale anisotropic Gaussian primitives explicitly represent the positions, shapes, orientations, opacities, and colors of rain streaks, from which rain-layer priors are generated through differentiable rendering. Outgoing and incoming triangle interactions model higher-order dependencies among these primitives, while Hodge decomposition separates edge flows into exact and coexact components. The resulting topological responses are incorporated into geometry-aware attention. These priors further guide an encoder--decoder network that jointly models spatial- and frequency-domain features. The network combines Gaussian-guided channel attention with multi-scale rain-layer fusion to suppress rain streaks. The rain-free image is then reconstructed by subtracting the fused rain layer and applying a learned residual correction. Experiments on four public benchmark datasets show that HGS-Former achieves the highest PSNR among the compared methods and the best or tied-best SSIM, while maintaining competitive perceptual quality. These results highlight the benefits of combining explicit geometric representations with topological reasoning for single-image deraining.
\end{abstract}

\begin{IEEEkeywords}
Single-image deraining, 2D Gaussian splatting, simplicial complex learning.
\end{IEEEkeywords}

\section{Introduction}

\IEEEPARstart{S}{ingle-image} deraining aims to recover a clean scene from a rain-degraded image and supports vision applications such as autonomous driving and intelligent surveillance. Unlike random noise, rain streaks typically exhibit elongated, semi-transparent structures with locally consistent orientations. Their scales, densities, and orientations vary with imaging conditions, making them difficult to distinguish from scene structures such as tree branches, road markings, and building edges. A single image may also contain both sparse, faint rain streaks and dense, bright ones, while local occlusions and exposure variations further complicate rain-layer estimation. Insufficient suppression leaves residual rain streaks, whereas excessive suppression can remove fine scene details. Recent surveys~\cite{ref1,ref2,ref3} highlight that distinguishing rain-induced degradations from scene content while preserving structural details remains a central challenge under complex rain conditions.

Early methods employed discriminative sparse coding~\cite{ref4} and layer priors~\cite{ref5} to separate rain streaks from background content. Deep detail networks~\cite{ref6}, progressive networks~\cite{ref7}, and multi-scale fusion methods~\cite{ref8} improved restoration performance. Model-driven approaches~\cite{ref9} incorporated optimization priors into neural networks, while dual graph convolution~\cite{ref10} and hypergraph convolution~\cite{ref11} strengthened the modeling of structural dependencies. Deraining Transformers~\cite{ref12} and sparse Transformers~\cite{ref13} modeled long-range dependencies, whereas frequency-domain deraining methods~\cite{ref14} investigated spectral differences between rain streaks and background content. Despite these advances, two interrelated limitations remain in rain-streak modeling. First, the positions, scales, orientations, and opacities of rain streaks are typically represented implicitly through learned features, without a unified, renderable parameterization of their geometric and appearance properties. Second, existing approaches primarily model relationships among learned features rather than explicitly characterizing higher-order triangle interactions and edge-flow properties among rain-streak primitives. These limitations make it more difficult to distinguish rain-induced degradations from visually similar background structures, potentially leaving residual rain streaks or removing fine scene details. In particular, pairwise similarity alone may be insufficient to capture the complex spatial relationships among collinear, overlapping, or locally clustered rain streaks.

These challenges suggest that rain-streak modeling requires not only characterizing the geometry of individual degradation components but also capturing higher-order spatial relationships among them. Two-dimensional (2D) anisotropic Gaussian primitives enable differentiable modeling of position, shape, and appearance, and have shown promise for image representation~\cite{ref15}. Combinatorial Hodge theory~\cite{ref16} and topological analysis of simplicial complexes~\cite{ref17} provide mathematical tools for characterizing distinct types of edge relationships. Integrating explicit rain-streak representations with higher-order topological reasoning offers a way to impose feature constraints tailored to rain-layer estimation and background texture preservation. The rain layer obtained through differentiable rendering can also serve as a prior propagated across scales and receive direct rain-layer supervision, thereby linking geometric estimation with background restoration. The complementarity between frequency- and spatial-domain representations~\cite{ref18,ref19} further supports the integration of local rain-streak discrimination with global contextual information for image restoration, and recent studies have extended this idea to dual-domain spectral modulation~\cite{ref20} and physically informed weather priors~\cite{ref21}.

Motivated by these observations, we propose HGS-Former, a single-image deraining framework that combines Hodge-filtered simplicial complex reasoning with two-dimensional (2D) Gaussian splatting within a joint frequency- and spatial-domain restoration architecture. Explicit rain-layer priors guide rain suppression and background detail recovery. Our main contributions are as follows:

\begin{enumerate}
    \item We introduce a multi-scale 2D Gaussian representation of rain streaks in which learnable parameters jointly describe their center positions, anisotropic scales, principal orientations, opacities, and colors. Differentiable splatting produces a continuous rain layer and associated geometric priors, enabling explicit modeling of nonuniform rain streaks across different scales and orientations. These priors provide interpretable spatial cues for subsequent feature selection.

    \item We develop a Hodge-filtered simplicial complex reasoning module that establishes directed pairwise relationships among Gaussian primitives and models local higher-order dependencies through outgoing and incoming triangle interactions. The module further decomposes edge flows into exact and coexact components and incorporates the resulting topological responses into geometry-aware attention and node-message updates, enhancing the characterization of structural dependencies among rain-streak primitives.

    \item We construct a Gaussian-guided encoder--decoder network for joint frequency- and spatial-domain restoration, integrating Gaussian-guided channel attention, multi-scale rain-layer fusion, and residual correction to suppress rain streaks while preserving image details. Experiments on four public benchmark datasets show that HGS-Former achieves the highest PSNR and the best or tied-best SSIM, together with competitive perceptual quality. Ablation studies further confirm the contributions of the individual components.
\end{enumerate}

\section{Related Work}

\subsection{Single Image Deraining}

Research on single-image deraining has evolved from methods based on analytical priors toward deep feature learning and structural relationship modeling. Luo~\textit{et al.}~\cite{ref4} employed discriminative sparse coding to separate rain streaks from background content, whereas Li~\textit{et al.}~\cite{ref5} introduced layer priors. Yang~\textit{et al.}~\cite{ref22} jointly addressed rain-streak detection and removal, and Fu~\textit{et al.}~\cite{ref6} proposed a deep detail network to recover high-frequency information. Density-aware multi-stream networks~\cite{ref23} learned complementary representations for different rain densities, while recurrent squeeze-and-excitation networks~\cite{ref24} aggregated contextual information. Progressive deraining~\cite{ref7} and multi-scale progressive fusion~\cite{ref8} improved information exchange across stages and scales. Model-driven networks~\cite{ref9} integrated iterative optimization with deep learning, multi-stage progressive restoration~\cite{ref25} refined restoration across successive stages, and the residue channel prior~\cite{ref26} emphasized the preservation of scene structures.

Attention-based architectures such as Uformer~\cite{ref27} and Restormer~\cite{ref28} have provided general-purpose backbones for image restoration. The De-Raining Transformer~\cite{ref12}, CNN--Transformer fusion~\cite{ref29}, sparse Transformers~\cite{ref13}, and gated non-local residual learning~\cite{ref30} have strengthened the modeling of long-range dependencies, whereas dual graph convolution~\cite{ref10} and continual-learning hypergraph convolution~\cite{ref11} extended relational modeling beyond conventional feature interactions. More recent approaches have explored frequency-domain contrastive constraints~\cite{ref14}, pixel-adaptive unfolding combined with state-space modeling~\cite{ref31}, and lightweight global modeling~\cite{ref32}. Related surveys~\cite{ref1,ref2,ref3} review advances in single-image deraining, all-in-one image restoration, and adverse-weather image restoration, respectively. Despite these developments, most existing methods distinguish rain streaks from background content through features defined on pixel grids, feature maps, or predefined relational structures. Although graph- and hypergraph-based methods can propagate information across regions, rain-streak attributes such as principal orientation, transverse width, and opacity are often not explicitly represented as renderable parameters during reasoning. This indirect representation can make it difficult to separate rain streaks from fine linear textures, particularly when their spatial patterns overlap.

\subsection{Explicit Degradation Modeling and Gaussian Primitives}

Explicit representations describe image content or degradation components using controllable parameters, providing an alternative approach to modeling rain-streak geometry. NeRF~\cite{ref33} represents scenes through implicit radiance fields, whereas 3D Gaussian Splatting (3DGS)~\cite{ref34} employs differentiable Gaussian primitives for efficient scene rendering. In contrast, 2D Gaussian Splatting (2DGS)~\cite{ref35} represents scene surfaces using oriented 2D Gaussian primitives to improve geometric reconstruction. Beyond these scene-level representations, image-plane Gaussians can construct a continuous image representation directly from their centers, covariances, and colors. Anisotropic covariance controls the spatial extent along the principal axis and its perpendicular direction, making such primitives suitable for modeling elongated structures with distinct orientations. For image representation, GaussianImage~\cite{ref15} uses 2D Gaussians to achieve efficient representation and compression, while GaussianSR~\cite{ref36} applies Gaussian-based representations to arbitrary-scale super-resolution. Hierarchical 2D Gaussians~\cite{ref37} and Instant GaussianImage~\cite{ref38} investigate large-scale image representation and adaptive fitting, respectively. Sparse Gaussian representations have also been applied to dataset distillation~\cite{ref39}, while GaussianVision~\cite{ref40} explores the alignment of compressed Gaussian representations with vision-language models. These studies primarily focus on image fitting, reconstruction, and compression, emphasizing representation efficiency and reconstruction accuracy, with relatively limited attention to structural dependencies among degradation primitives.

In image restoration, LL-GaussianImage~\cite{ref41} and LL-GaussianMap~\cite{ref42} employ 2D Gaussians for low-light image enhancement and gain-field estimation, respectively. Dehaze-GaussianImage~\cite{ref43} employs explicit Gaussian representations for image dehazing, whereas Fi-Gaussian~\cite{ref44} incorporates frequency-aware Gaussian aggregation. Gaussian Light Field Splatting~\cite{ref45} integrates Gaussian illumination priors into a vision Transformer, and GKI-Net~\cite{ref46} combines Gaussian representations with implicit networks for image dehazing. Beyond image restoration, KGS-GCN~\cite{ref47} combines Gaussian motion representations with probabilistic topology for skeleton-based action recognition. Rain-streak modeling, however, presents distinct requirements due to the strongly anisotropic, elongated shapes of rain streaks and their direction-dependent spatial relationships. This motivates a primitive-based representation that supports both rain-layer rendering and higher-order reasoning about relationships among primitives. Existing Gaussian-based restoration approaches generally focus on representing illumination fields, transmission properties, or clean scenes. Our approach instead represents rain streaks as a separate renderable layer and explicitly models the spatial relationships among rain-streak primitives.

\begin{figure*}[t]
    \centering
    \includegraphics[width=\textwidth]{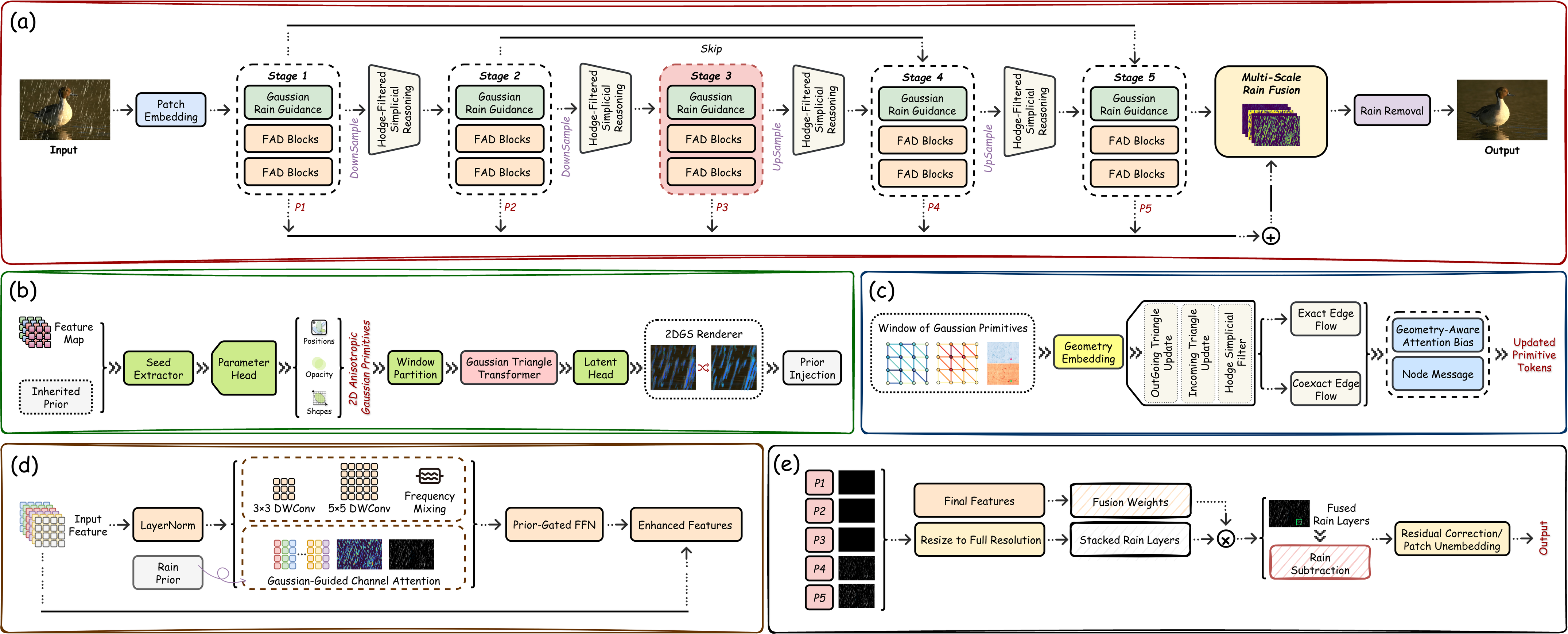}
    \caption{Overall architecture of HGS-Former: (a) five-stage encoder--decoder; (b) Gaussian rain-streak prior; (c) simplicial complex reasoning; (d) FAD block; (e) multi-scale rain-layer fusion and reconstruction.}
    \label{fig:overall_framework}
\end{figure*}

\subsection{Topological and Spatial--Frequency Representation Learning}

Topological signal processing provides a theoretical foundation for modeling structural relationships beyond pairwise adjacency. Combinatorial Hodge theory~\cite{ref16} and Helmholtz--Hodge decomposition~\cite{ref48} decompose edge flows into gradient-like, curl-like, and harmonic components. Specifically, the exact component represents gradient-like relationships induced by differences in node potentials, whereas the coexact component describes curl-like relationships supported by oriented triangular faces. This decomposition provides a mathematical basis for distinguishing distinct forms of neighborhood interactions. Random walks on simplicial complexes and the normalized Hodge 1-Laplacian~\cite{ref17}, together with topological signal processing on simplicial complexes~\cite{ref49}, describe interactions among nodes, edges, and faces. Simplicial Neural Networks~\cite{ref50} and message-passing simplicial networks~\cite{ref51} incorporate higher-order adjacency into feature learning, while Hodgelets~\cite{ref52} construct local spectral representations of edge flows. Simplicial convolutional networks~\cite{ref53} and simplicial convolutional filters~\cite{ref54} perform topological filtering based on upper and lower adjacencies. Generalized simplicial attention~\cite{ref55}, Hodge-aware convolution~\cite{ref56}, and Hodge--Laplacian-based heterogeneous graph attention~\cite{ref57} incorporate higher-order topological information into feature interactions, as summarized in the survey~\cite{ref58}. However, these methods primarily address structured signals defined on predefined topologies, and their connection to the geometric relationships among continuous rain-streak primitives remains insufficiently explored. In particular, relative orientations, distances, and degrees of overlap among primitives are continuous geometric attributes that are not fully captured by the combinatorial adjacency of a fixed simplicial complex alone.

In frequency-domain restoration, Fast Fourier Convolution~\cite{ref59} captures long-range contextual information through spectral operations, whereas Focal Frequency Loss~\cite{ref60} emphasizes frequency components that are difficult to reconstruct. Frequency-domain Transformers~\cite{ref61}, Fourier prior-based two-stage restoration~\cite{ref62}, and FFT--Transformer fusion~\cite{ref18} explore different ways to leverage global frequency information. MambaLLIE~\cite{ref63} integrates global and local information through state-space modeling for low-light image enhancement. Multi-domain restoration learning~\cite{ref19} combines spatial, wavelet, and Fourier representations to exploit complementary information across domains. However, frequency-domain features alone do not explicitly encode the spatial positions and orientations of rain streaks. Combining frequency-domain representations with renderable rain-layer priors and Hodge-based edge-flow information allows local geometric relationships to guide global frequency interactions, offering a way to balance rain-streak suppression and image detail preservation.

\section{Proposed Method}
\label{sec:method}

\subsection{Overall Framework and Multi-Scale Information Flow}
\label{sec:framework}

Given a normalized rainy image $I$, HGS-Former first predicts 2D Gaussian primitives at multiple feature scales. These primitives are refined through triangle interactions and Hodge filtering, and then used to generate a rain-layer prior via differentiable 2D splatting. Subsequently, a backbone that jointly processes frequency- and spatial-domain features estimates a fused rain layer and a signed detail correction to produce the restored image. The overall mapping is formulated as
\begin{equation}
\mathcal{H}_{\Theta}: I \mapsto \{F_s,P_s,G_s\}_{s=1}^{5} \mapsto R,\,C,\,T.
\label{eq:overall_mapping}
\end{equation}

As shown in Fig.~\ref{fig:overall_framework}(a), the proposed network adopts a symmetric five-stage encoder--decoder architecture. The input is first processed by a $3\times3$ convolution for patch embedding, followed by two downsampling operations using convolution and PixelUnshuffle. After the bottleneck stage, features are upsampled using PixelShuffle and concatenated with the corresponding encoder features. A subsequent $1\times1$ projection adjusts the channel dimensions. The three encoder stages and two decoder stages operate at the original, $1/2$, $1/4$, $1/2$, and original resolutions, respectively. Each stage consists of a Gaussian Rain Guidance (GRG) branch and several Frequency-domain Attention Deraining (FAD) blocks. The GRG branch generates a rain layer that can be directly supervised and injects the resulting prior into the features, while the FAD blocks repeatedly perform local--global feature interactions within each stage. The stage-wise computation is formulated as

\begin{equation}
\begin{aligned}
(F_1,P_1)&=\Phi_1^{E}(I),\\
(F_2,P_2)&=\Phi_2^{D_1}(F_1;P_1),\\
(F_3,P_3)&=\Phi_3^{D_2}(F_2;P_2),\\
(F_4,P_4)&=\Phi_4^{S_2}\!\left(U_1(F_3,F_2);\widetilde{P}_4\right),\\
(F_5,P_5)&=\Phi_5^{S_1}\!\left(U_2(F_4,F_1);\widetilde{P}_5\right),
\end{aligned}
\label{eq:stage_flow}
\end{equation}
where $E$, $D$, $U$, and $S$ denote shallow feature embedding, downsampling, upsampling, and skip connection fusion, respectively, while $\Phi_s$ represents prior generation and feature updates within the $s$-th stage. The default backbone employs 32, 64, 128, 64, and 32 channels across the five stages, with 4, 8, 10, 8, and 4 FAD blocks, respectively. In addition to image features, dense priors containing rain color, opacity, orientation, and latent variables are propagated across stages. During decoding, the encoder prior at the corresponding resolution is averaged with the upsampled prior from the preceding stage, yielding the inherited priors $\widetilde{P}_4$ and $\widetilde{P}_5$. This strategy helps prevent rain streaks from being missed due to resolution changes:

\begin{equation}
\widetilde{P}_4=\frac{1}{2}\left(P_2+U(P_3)\right),\qquad
\widetilde{P}_5=\frac{1}{2}\left(P_1+U(P_4)\right).
\label{eq:prior_inheritance}
\end{equation}

At each stage, the Gaussian primitives are re-estimated, and the rendered prior undergoes a learnable $1\times1$ projection before being added to the backbone features. Fig.~\ref{fig:overall_framework}(b)--(e) illustrate Gaussian primitive generation, simplicial complex reasoning, the FAD block, and multi-scale rain-layer fusion, respectively.

\subsection{Explicit 2D Gaussian Rain Modeling and Differentiable Splatting}
\label{sec:gaussian}

Let $F_s$ denote the feature map at stage $s$. The GRG branch first extracts seed features using pointwise convolution, depthwise convolution, and GELU activation. If an inherited prior is available, it is resized through bilinear interpolation, projected into the feature space, and added to the seed features. The resulting features are then average-pooled with a stride of 4 and divided into non-overlapping $4\times4$ primitive windows. Each window contains 16 anchors, and a Parameter Head predicts a 9-dimensional raw parameter vector $q_i$ for each anchor. Rather than directly using these raw parameters as physical quantities, we apply constrained decoding to obtain the center offset, major and minor axis scales, orientation, opacity, and RGB color:
\begin{equation}
\begin{aligned}
\delta_i &= 0.45\,s\tanh\left(q_{i,0:2}\right),\\
\sigma_i^{\min} &= s\left(0.12+0.28\,\sigma(q_{i,2})\right),\\
\sigma_i^{\mathrm{maj}} &= \sigma_i^{\min}+s\left(0.25+0.35\,\sigma(q_{i,3})\right),\\
\theta_i &= \pi\tanh(q_{i,4}),\quad \alpha_i=\sigma(q_{i,5}),\\
c_i &= \sigma(q_{i,6:9})\in(0,1)^{3},
\end{aligned}
\label{eq:parameter_decoding}
\end{equation}
where $\sigma$ and $\tanh$ denote the Sigmoid and hyperbolic tangent functions, respectively, with $s=4$. The center offset is bounded by $0.45s$, while the minor-axis scale remains positive and the major-axis scale is always larger than the minor-axis scale. The orientation is subsequently encoded as a sine--cosine pair. Thus, the 9-dimensional raw output corresponds to 10 decoded attributes rather than 10 independent degrees of freedom. Each anchor is positioned at the center of its sampling grid cell. The anisotropic shape of each 2D Gaussian primitive is defined by a rotated covariance matrix:
\begin{equation}
\begin{aligned}
\mu_i&=a_i+\delta_i,\\
\Sigma_i&=Q(\theta_i)\,
\operatorname{diag}\!\left(\left(\sigma_i^{\mathrm{maj}}\right)^{2},\left(\sigma_i^{\min}\right)^{2}\right)
Q(\theta_i)^{\top}.
\end{aligned}
\label{eq:covariance}
\end{equation}

We accumulate the responses of 2D Gaussian kernels on the image plane. After refining the initial Gaussian primitives through triangle interactions and Hodge filtering, we perform differentiable splatting using the updated parameters. For each pixel $p$, only candidate primitives within three grid cells along each grid axis are considered, corresponding to a $7\times7$ neighborhood around its anchor cell:
\begin{equation}
w_{ip}=\alpha_i\exp\!\left(-\frac{1}{2}(p-\mu_i)^{\top}\Sigma_i^{-1}(p-\mu_i)\right),
\label{eq:splat_weight}
\end{equation}
\begin{equation}
d_s(p)=\sum_{i\in\mathcal{N}_3(p)}w_{ip},\qquad
A_s(p)=1-\exp\left(-d_s(p)\right).
\label{eq:density}
\end{equation}

\begin{figure}[t]
    \centering
    \includegraphics[width=\columnwidth]{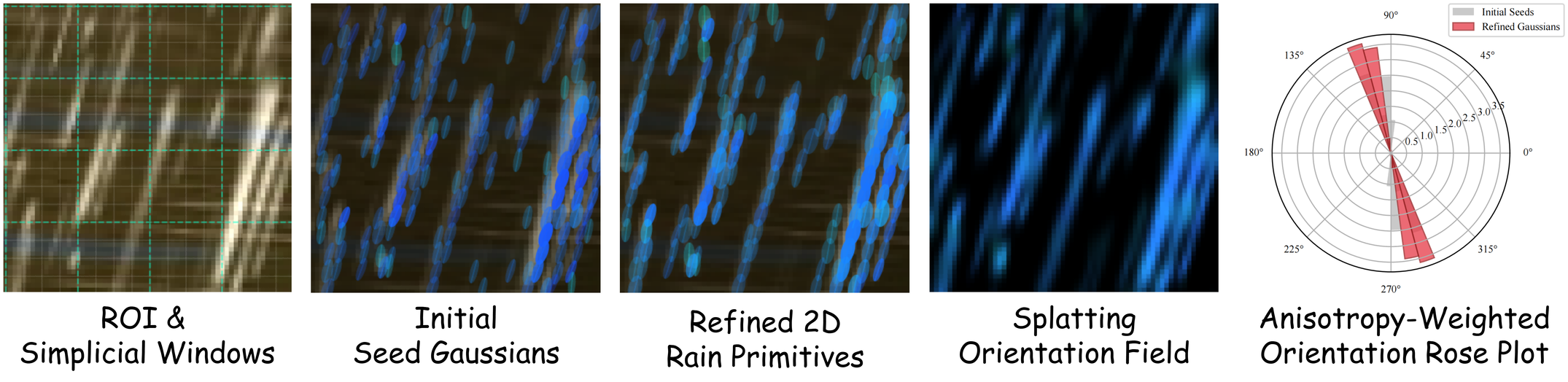}
    \caption{Geometric representation and orientation distribution of 2D Gaussian rain-streak primitives. From left to right: 1) local rain streaks and anchor windows; 2) initial Gaussian ellipses; 3) Gaussian ellipses refined through triangle interactions and Hodge filtering; 4) rendered orientation field; 5) anisotropy-weighted orientation statistics before and after refinement.}
    \label{fig:gaussian_geometry}
\end{figure}

The RGB rain layer is obtained by directly accumulating the colors of Gaussian primitives weighted by their unnormalized responses, while the total density is mapped to a bounded opacity through an exponential function. Since $\theta$ and $\theta+\pi$ represent the same ellipse but yield opposite orientation labels, we adopt a double-angle encoding to eliminate this ambiguity. The encoded orientation and a learned 8-dimensional latent vector are then normalized by the accumulated density and scaled by the opacity. The resulting dense prior is formulated as
\begin{equation}
\begin{aligned}
R_s(p)&=\sum_{i\in\mathcal{N}_3(p)}w_{ip}c_i,\\
H_s(p)&=\frac{A_s(p)}{d_s(p)+\varepsilon}\sum_{i\in\mathcal{N}_3(p)}w_{ip}
\left[\cos 2\theta_i,\ \sin 2\theta_i,\ \ell_i\right],\\
P_s&=\left[R_s,\,A_s,\,H_s\right]\in\mathbb{R}^{14},\qquad \ell_i\in\mathbb{R}^{8},
\end{aligned}
\label{eq:dense_prior}
\end{equation}
where the 14 channels of $P_s$ consist of the 3-channel RGB rain layer $R_s$, the 1-channel opacity map $A_s$, the 2-channel double-angle orientation representation, and the 8-channel latent features. During rendering, neighboring primitives are first gathered across the entire primitive grid, and their contributions are then mapped back to the pixel plane. This allows Gaussian responses to extend across the boundaries of $4\times4$ reasoning windows, preventing discontinuities in rain streaks at window boundaries. Since the accumulated colors are not normalized by density, $R_s$ represents the learned visible rain contribution rather than a probability distribution. In contrast, the opacity map $A_s$ remains bounded between 0 and 1. To illustrate the geometric changes introduced by primitive refinement, Fig.~\ref{fig:gaussian_geometry} overlays the initial and refined Gaussian ellipses on the same rain-streak region. It also presents the rendered orientation field and the anisotropy-weighted orientation statistics of Gaussian primitives across the entire image.

\subsection{Hodge-Filtered Simplicial Reasoning}
\label{sec:hodge}

Primitive attributes alone are insufficient to distinguish overlapping rain streaks from linear background structures. To address this limitation, we construct directed pairwise representations within each $4\times4$ primitive window and capture higher-order contextual information through triangle interactions. Specifically, we first compute the geometric compatibility between each pair of primitives $i$ and $j$ using a joint covariance metric. The combined covariance assigns direction-dependent penalties to center displacements, while scale ratios and orientation consistency are incorporated as separate relational features for subsequent learning. In practice, we use a clipped negative squared Mahalanobis distance to characterize spatial compatibility without interpreting it as a normalized overlap probability:
\begin{equation}
\begin{aligned}
\log o_{ij}&=\operatorname{clip}\!\left(-\frac{1}{2}\Delta\mu_{ij}^{\top}
\left(\Sigma_i+\Sigma_j\right)^{-1}\Delta\mu_{ij},\,-12,\,0\right),\\
g_{ij}&=\Big[\Delta\mu_{ij}/16,\ \log\left(\sigma_i^{\mathrm{maj}}/\sigma_j^{\mathrm{maj}}\right),\
\log\left(\sigma_i^{\min}/\sigma_j^{\min}\right),\\
&\qquad \cos 2(\theta_i-\theta_j),\ \log o_{ij},\ \alpha_i,\ \alpha_j\Big]\in\mathbb{R}^{8}.
\end{aligned}
\label{eq:compatibility}
\end{equation}

The geometric descriptor consists of the normalized center displacement, logarithmic scale ratios along the two axes, double-angle orientation similarity, logarithmic spatial compatibility, and the opacities of both primitives. This descriptor is concatenated with the two normalized seed tokens and processed by a two-layer projection to obtain the initial directed pair representation:
\begin{equation}
z_{ij}^{0}=\operatorname{MLP}\!\left(\left[\operatorname{LN}(t_i),\,\operatorname{LN}(t_j),\,g_{ij}\right]\right),\qquad
Z^{0}\in\mathbb{R}^{16\times16\times d_p}.
\label{eq:initial_pair}
\end{equation}

Pairwise similarity alone may incorrectly connect collinear but unrelated structures. To address this issue, we introduce the Gaussian Triangle Transformer (GTT), which sequentially performs Outgoing Triangle Update and Incoming Triangle Update. The outgoing interaction aggregates the relations $(i,k)$ and $(j,k)$ that share the same endpoint $k$, while the incoming interaction aggregates $(k,i)$ and $(k,j)$ that share the same starting point $k$. Both updates employ element-wise multiplication of relation-channel features, together with input gating, output gating, and residual scaling. Self-loops are excluded from the interactions:
\begin{equation}
\begin{aligned}
u_{ij}^{\mathrm{out}}&=\frac{1}{16}\sum_{k}a_{ik}\odot b_{jk},\qquad
Z^{o}=Z^{0}+\lambda_o\,\mathcal{G}_o\!\left(u^{\mathrm{out}},Z^{0}\right),\\
u_{ij}^{\mathrm{in}}&=\frac{1}{16}\sum_{k}a'_{ki}\odot b'_{kj},\qquad
Z^{\triangle}=Z^{o}+\lambda_i\,\mathcal{G}_i\!\left(u^{\mathrm{in}},Z^{o}\right).
\end{aligned}
\label{eq:triangle_update}
\end{equation}

Next, we construct a simplicial complex on the $4\times4$ grid by connecting horizontal and vertical neighbors along with a fixed diagonal in each grid cell, using a consistent edge orientation. Each square cell is divided into two triangles, resulting in 16 vertices, 33 edges with predefined orientations, and 18 triangular faces. Let $B_1$ and $B_2$ denote the vertex--edge and edge--face incidence matrices, respectively. Constructing edge flows solely from differences in node potentials would cause the curl component to degenerate. To avoid this, we first apply a nonlinear lifting function to the forward and reverse pair representations separately. For each oriented edge $e=(i,j)$, their difference is then weighted by geometric compatibility to obtain an antisymmetric edge signal:
\begin{equation}
f_e=\left[\mathcal{L}\!\left(z_{ij}^{\triangle}\right)-\mathcal{L}\!\left(z_{ji}^{\triangle}\right)\right]
\left(0.2+0.8\exp\left(\log o_{ij}\right)\right).
\label{eq:edge_signal}
\end{equation}

A simplicial complex satisfies the boundary-of-boundary property, which states that the boundary of a boundary is zero. Based on $B_1$ and $B_2$, we define orthogonal projection operators to decompose the edge flow into the exact component induced by node potential gradients and the coexact component associated with circulations around triangular faces:
\begin{equation}
\begin{aligned}
&B_1B_2=0,\\
&\Pi_{\mathrm{ex}}=B_1^{\top}\left(B_1B_1^{\top}\right)^{\dagger}B_1,\qquad
\Pi_{\mathrm{co}}=B_2\left(B_2^{\top}B_2\right)^{\dagger}B_2^{\top},
\end{aligned}
\label{eq:projection}
\end{equation}
\begin{equation}
f_{\mathrm{ex}}=\Pi_{\mathrm{ex}}f,\qquad f_{\mathrm{co}}=\Pi_{\mathrm{co}}f,
\label{eq:decomposition}
\end{equation}
where $\dagger$ denotes the Moore--Penrose pseudoinverse. Since the current planar triangulation forms a topological disk, its first-order harmonic space is trivial. Therefore, no separate learnable harmonic branch is introduced. For relationships extending along a common direction, the exact component can capture consistent variations in node potential differences, while the coexact component provides complementary responses to closed triangular interactions and local orientation conflicts. These components serve as structural descriptors for learning, without assuming that either component exclusively represents rain streaks or background structures. Subsequently, we apply first-order learnable filtering to the two components using the normalized lower and upper Hodge Laplacians:
\begin{equation}
\begin{aligned}
\tilde{f}_{\mathrm{ex}}&=G_0f_{\mathrm{ex}}+G_1L_1^{\downarrow}f_{\mathrm{ex}},\qquad
L_1^{\downarrow}\propto B_1^{\top}B_1,\\
\tilde{f}_{\mathrm{co}}&=C_0f_{\mathrm{co}}+C_1L_1^{\uparrow}f_{\mathrm{co}},\qquad
L_1^{\uparrow}\propto B_2B_2^{\top}.
\end{aligned}
\label{eq:hodge_filter}
\end{equation}

\begin{figure*}[t]
    \centering
    \includegraphics[width=0.92\textwidth]{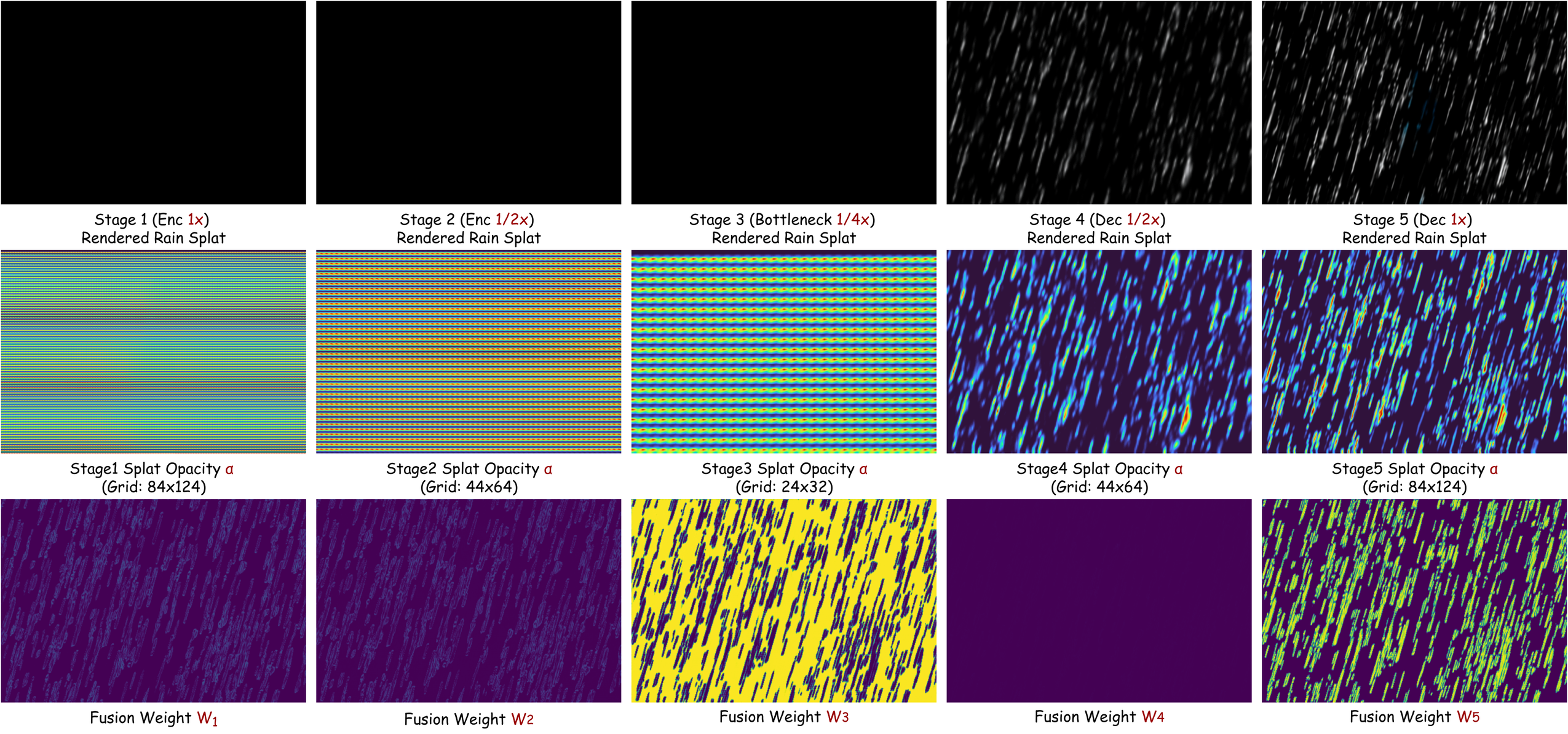}
    \caption{Generation and adaptive fusion of the five-stage rain-layer priors. From left to right: two encoder stages, the bottleneck stage, and two decoder stages. From top to bottom: the rendered RGB rain layers, dense opacity maps, and pixel-wise Softmax fusion weights at each stage, showing the rain-layer responses at different scales and the corresponding spatial allocation of fusion weights.}
    \label{fig:multiscale_rain}
\end{figure*}

The filtered edge features are incorporated into the tokens through two complementary paths. First, the exact and coexact features are concatenated and projected into edge biases for each attention head, with opposite signs assigned to reverse edges. Second, the absolute values of the incidence matrix are used to aggregate adjacent edge features into node messages. Direct aggregation using the signed incidence matrix $B_1$ is avoided because the property $B_1B_2=0$ would cancel the coexact component, resulting in the loss of circulation information:
\begin{equation}
b_{ij}=W_b\left[\tilde{f}_{\mathrm{ex},e},\tilde{f}_{\mathrm{co},e}\right],\qquad
b_{ji}=-b_{ij},
\label{eq:edge_bias}
\end{equation}
\begin{equation}
m_i=\frac{\sum_{e}\left|B_{1,ie}\right|\mathcal{M}_h\!\left(\tilde{f}_{\mathrm{ex},e},\tilde{f}_{\mathrm{co},e}\right)}
{\max\!\left(1,\sum_{e}\left|B_{1,ie}\right|\right)}.
\label{eq:node_message}
\end{equation}

Finally, GTT integrates content-based correlations, pairwise relation biases, Hodge-derived edge biases, and anisotropic Gaussian compatibility into geometry-aware attention. Each attention head applies Softmax over the 16 Gaussian primitives, while node messages are incorporated into token updates through a learnable scaling factor, followed by a feed-forward transformation. To incorporate the geometric reasoning results into Gaussian refinement, the updated tokens also predict small residual corrections to the raw Gaussian parameters. The refined parameters are then processed by the same Gaussian decoder:
\begin{equation}
\begin{aligned}
L_{ij}^{h}&=\frac{\left(q_i^{h}\right)^{\top}k_j^{h}}{\sqrt{d_h}}
+W_p^{h}z_{ij}^{\triangle}+b_{ij}^{h}
+\operatorname{softplus}(\gamma_h)\log o_{ij},\\
A_{ij}^{h}&=\operatorname{softmax}_j\!\left(L_{ij}^{h}\right),\\
t_i&=t_i+W_o\operatorname{Concat}_h\!\left(\sum_{j}A_{ij}^{h}v_j^{h}+\beta m_i\right),\\
t_i'&=t_i+\operatorname{FFN}(t_i).
\end{aligned}
\label{eq:attention}
\end{equation}
\begin{equation}
q_i'=q_i+0.1\,W_{\mathrm{ref}}t_i',\qquad
G_i=\operatorname{Decode}\!\left(q_i'\right),\qquad
\ell_i=W_{\mathrm{lat}}t_i'.
\label{eq:token_update}
\end{equation}

\subsection{Gaussian-Guided Spatial--Frequency Collaborative Restoration}
\label{sec:fad}

Each FAD block sequentially applies a Fused Fourier Conv Mixer, Gaussian-Guided Channel Attention (GGCA), and a Prior-Gated FFN, with two LayerNorm layers and three learnable residual scaling paths. The mixer first projects the input features using a pointwise convolution and splits them into two branches. Depthwise convolutions with $3\times3$ and $5\times5$ kernels are then applied to capture local variations. Subsequently, a 2D FFT is applied to the concatenated real-valued features, and the real and imaginary components of the resulting spectrum are jointly processed through learnable transformations. The transformed features are mapped back to the spatial domain using an inverse FFT and combined with the local responses. Finally, channel gating is applied to suppress irrelevant frequency and texture responses:
\begin{equation}
\begin{aligned}
a,b&=\operatorname{Split}\!\left(W_{1\times1}x\right),\\
u&=\left[\operatorname{GELU}\!\left(DW_{3\times3}(a)\right),\operatorname{GELU}\!\left(DW_{5\times5}(b)\right)\right],\\
\mathcal{M}(x)&=\operatorname{CA}\!\left(W_{\mathrm{out}}u+\mathcal{F}^{-1}\left(\Psi\!\left(\mathcal{F}(u)\right)\right)\right).
\end{aligned}
\label{eq:fourier_mixer}
\end{equation}

Unlike conventional attention mechanisms operating on $HW$ spatial tokens, GGCA normalizes the channel features of each attention head along the $HW$ dimension and computes transposed attention across channels. This avoids constructing a global spatial attention matrix whose size grows quadratically with the number of pixels. Furthermore, the rendered Gaussian prior provides bounded modulation of the features used to generate queries, keys, and values, rather than directly suppressing rain-affected regions through hard masking:
\begin{equation}
\begin{aligned}
\hat{\tau}_0&=1+0.25\tanh\left(W_P P_s\right),\\
Q,K,V&=\operatorname{Split}\!\left(DW_{3\times3}\!\left(W_{1\times1}x\odot\hat{\tau}_0\right)\right),\\
A\!\left(x,P_s\right)&=W_o\operatorname{softmax}\!\left(\frac{QK^{\top}}{\tau}\right)V.
\end{aligned}
\label{eq:ggca}
\end{equation}

The subsequent FFN uses pointwise projection, depthwise convolution, and GELU-based gating. Its additional prior modulation factor is bounded between 0.5 and 1.5. The mixer, GGCA, and FFN each retain a residual connection:
\begin{equation}
\begin{aligned}
g\!\left(x,P_s\right)&=\operatorname{GELU}(a)\odot b\odot\left(1+0.5\tanh\left(W_P'P_s\right)\right),\\
y&=x+\lambda_M\mathcal{M}\!\left(\operatorname{LN}(x)\right)
+\lambda_AA\!\left(\operatorname{LN}(x),P_s\right),\\
\operatorname{FAD}\!\left(x,P_s\right)&=y+\lambda_FW_f\,g\!\left(\operatorname{LN}(y),P_s\right).
\end{aligned}
\label{eq:fad_block}
\end{equation}

The rain-layer estimates from the five stages differ in spatial resolution and response distribution. Fig.~\ref{fig:multiscale_rain} presents the RGB rain layers, opacity maps, and corresponding Softmax fusion weights, with the results for each stage aligned by column to illustrate how priors at different scales contribute to the final rain-layer estimation. Rather than directly averaging the five rain layers $R_s$, we adopt an adaptive Multi-Scale Rain Fusion strategy. Specifically, a $1\times1$ convolution is applied to the final-stage features to predict five scale-specific scores for each pixel. These scores are normalized using Softmax along the stage dimension to obtain pixel-wise fusion weights. The RGB rain layers are then resized to the original resolution through bilinear interpolation and combined using the corresponding weights:
\begin{equation}
\begin{aligned}
W_s(p)&=\frac{\exp\!\left(W_{1\times1}\!\left(F_5\right)_s(p)\right)}
{\sum_{r=1}^{5}\exp\!\left(W_{1\times1}\!\left(F_5\right)_r(p)\right)},\\
R(p)&=\sum_{s=1}^{5}W_s(p)\,U_s\!\left(R_s\right)(p).
\end{aligned}
\label{eq:multi_scale_fusion}
\end{equation}

Subsequently, the final-stage features, fused rain layer, and final-stage opacity map are concatenated and fed into a Patch Unembedding module to predict a signed residual correction $C$. The final rain-free image is reconstructed by subtracting the estimated rain layer from the input image and adding the residual correction:
\begin{equation}
\begin{aligned}
C&=\operatorname{PatchUnembed}\!\left(\left[F_5,R,A_5\right]\right),\\
\hat{T}&=\operatorname{Crop}\!\left(I-R+C\right).
\end{aligned}
\label{eq:reconstruction}
\end{equation}

\begin{figure}[t]
    \centering
    \includegraphics[width=\columnwidth]{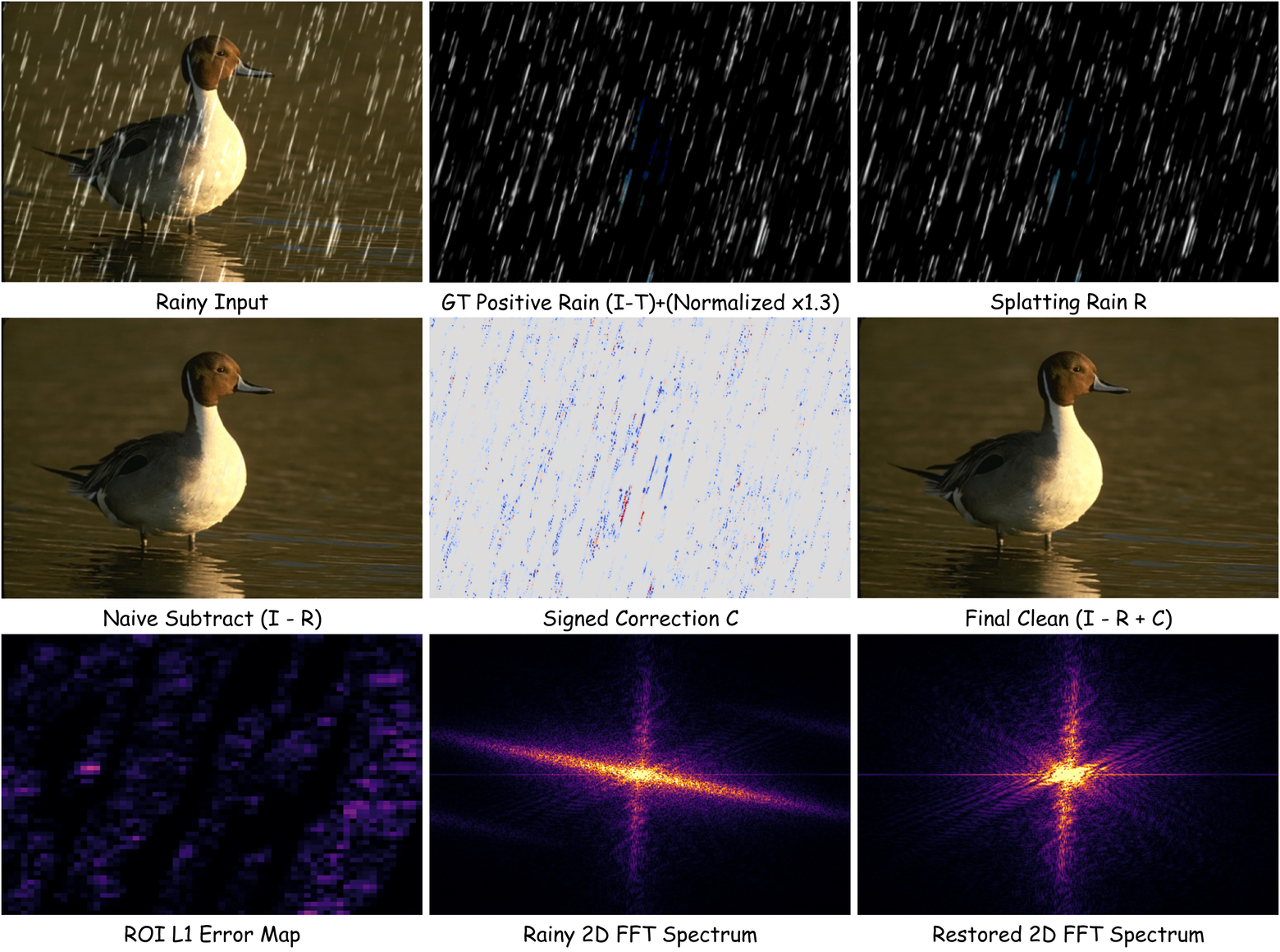}
    \caption{Reconstruction process using explicit rain-layer estimation and signed residual correction. From left to right: rainy input, positive rain-residual reference, rendered rain layer, direct subtraction result, signed residual correction, and final restored image. The bottom row presents local error maps and 2D Fourier spectra before and after deraining, illustrating the respective contributions of rain-layer subtraction and detail correction.}
    \label{fig:reconstruction}
\end{figure}

To illustrate the different roles of rain-layer subtraction and residual correction, Fig.~\ref{fig:reconstruction} presents the estimated rain layer, the result of direct subtraction, the signed residual correction, and the final restored image. Local error maps and 2D Fourier spectra before and after restoration are also provided for comparison.

\subsection{Joint Objective and Optimization Details}
\label{sec:objective}

To jointly supervise the restored image and the explicit rain layer, we train the network using paired rainy images $I$ and clean ground-truth images $T$. Rain streaks typically appear as positive intensity residuals. However, factors such as saturation, dark rain streaks, and reflections may introduce negative residuals. Therefore, we retain only the positive component of the per-channel difference as the rain-layer supervision target, while the remaining differences are handled by the signed residual correction branch:
\begin{equation}
R^{\star}(p)=\max\left(I(p)-T(p),\,0\right),\qquad p\in\Omega.
\label{eq:rain_target}
\end{equation}

For background restoration, we combine Charbonnier loss, mean squared error (MSE), structural similarity (SSIM) loss, and a frequency-domain loss based on complex Fourier coefficients. The frequency-domain term computes the mean magnitude of the differences between complex Fourier coefficients obtained using rFFT2 with orthonormal normalization. It therefore constrains both the real and imaginary components of the spectrum, rather than only the magnitude spectrum. During training, SSIM is computed on the restored RGB images using a local Gaussian window, while evaluation may be performed on the luminance channel according to the benchmark protocol. In the following equations, $\langle\cdot\rangle$ denotes averaging over the batch, channel, and spatial dimensions, and $\varepsilon=10^{-3}$. The individual loss terms are defined as
\begin{equation}
\begin{aligned}
\mathcal{L}_{\mathrm{ch}}&=\left\langle\sqrt{\left\|\hat{T}-T\right\|^{2}+\varepsilon^{2}}\right\rangle,\\
\mathcal{L}_{\mathrm{mse}}&=\left\langle\left\|\hat{T}-T\right\|^{2}\right\rangle,\\
\mathcal{L}_{\mathrm{ssim}}&=1-\operatorname{SSIM}\!\left(\hat{T},T\right),\\
\mathcal{L}_{\mathrm{freq}}&=\left\langle\left|\operatorname{rFFT2}\!\left(\hat{T}\right)-\operatorname{rFFT2}\!\left(T\right)\right|\right\rangle.
\end{aligned}
\label{eq:restoration_loss}
\end{equation}

Rain-layer supervision consists of the $L_1$ loss on the full-resolution fused rain layer and the stage-wise $L_1$ loss on the five-stage rain-layer pyramid, where $L_1$ denotes the mean absolute error. The supervision target for each stage is obtained by resizing the positive rain residual to the corresponding resolution using area interpolation. This avoids forcing low-resolution Gaussian representations to reconstruct fine pixel-level high-frequency details:
\begin{equation}
\begin{split}
\mathcal{L}_{\mathrm{rain}}&=\left\|R-R^{\star}\right\|_1,\\
\mathcal{L}_{\mathrm{pyr}}&=\frac{1}{5}\sum_{s=1}^{5}\left\|R_s-\mathcal{D}_{s}^{\mathrm{area}}\!\left(R^{\star}\right)\right\|_1.
\end{split}
\label{eq:rain_loss}
\end{equation}

\begin{figure*}[t]
    \centering
    \includegraphics[width=0.93\textwidth]{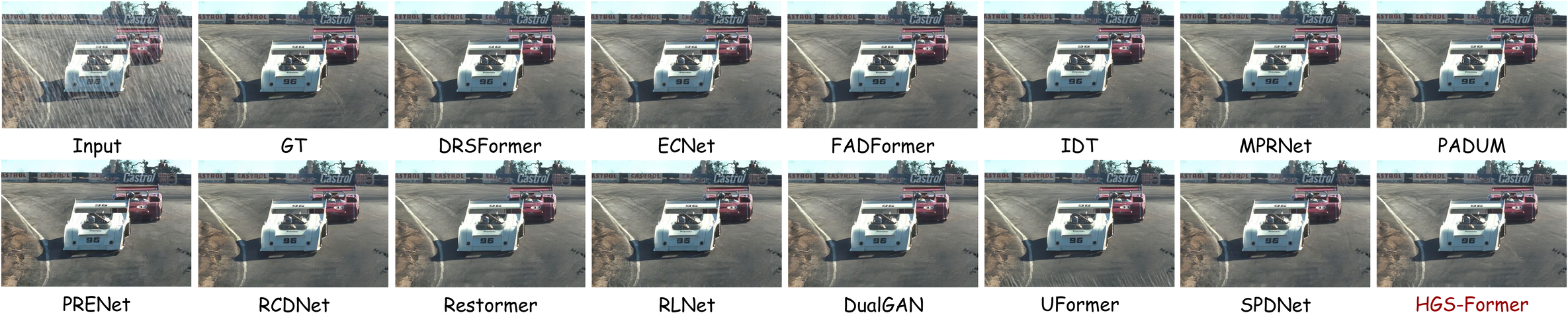}
    \caption{Visual comparison of HGS-Former with state-of-the-art deraining methods on the DDN dataset.}
    \label{fig:ddn}
\end{figure*}

\begin{figure*}[t]
    \centering
    \includegraphics[width=0.93\textwidth]{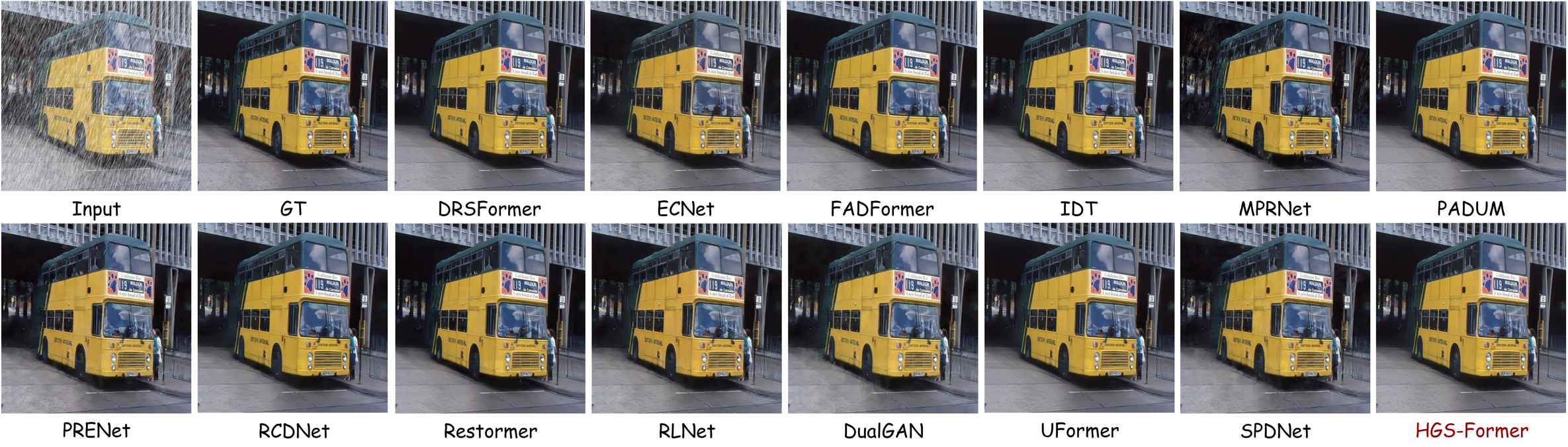}
    \caption{Visual comparison of HGS-Former with state-of-the-art deraining methods on the DID dataset.}
    \label{fig:did}
\end{figure*}

\begin{figure*}[t]
    \centering
    \includegraphics[width=0.93\textwidth]{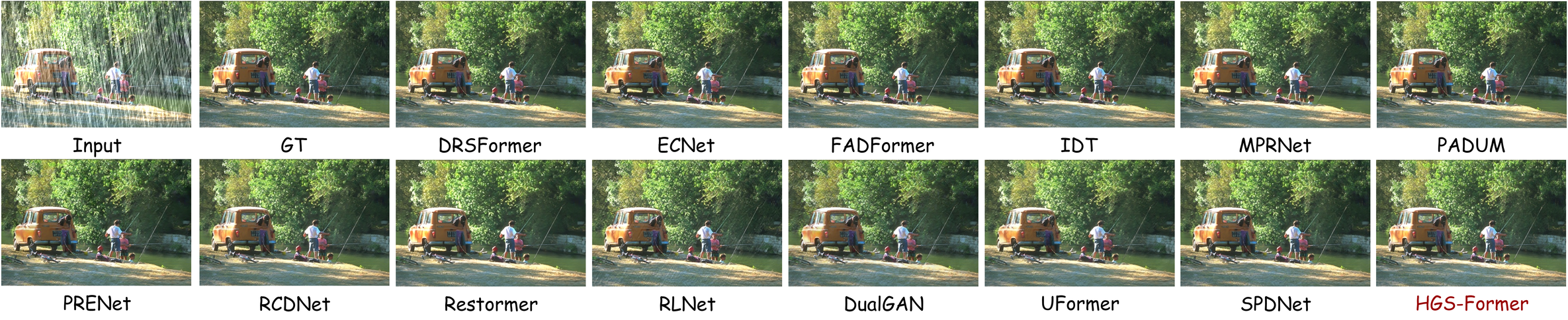}
    \caption{Visual comparison of HGS-Former with state-of-the-art deraining methods on the Rain200H dataset.}
    \label{fig:rain200h}
\end{figure*}

To enforce cross-scale consistency among the estimated rain layers, we compare the predictions from stages 1 and 2, stages 2 and 3, and stages 5 and 2. Before computing the loss, the higher-resolution rain layers are downsampled to the corresponding lower resolutions:
\begin{equation}
\begin{aligned}
\mathcal{L}_{\mathrm{con}}=\frac{1}{3}\Big(&\left\|\mathcal{D}_{2}^{\mathrm{area}}\!\left(R_1\right)-R_2\right\|_1
+\left\|\mathcal{D}_{3}^{\mathrm{area}}\!\left(R_2\right)-R_3\right\|_1\\
&+\left\|\mathcal{D}_{2}^{\mathrm{area}}\!\left(R_5\right)-R_2\right\|_1\Big).
\end{aligned}
\label{eq:consistency_loss}
\end{equation}

Geometric regularization consists of primitive-level opacity sparsity and orientation smoothness. $\alpha_s$ denotes the opacity of Gaussian primitives at the anchor points, rather than the rendered dense opacity map $A_s$. The opacity sparsity term prevents the model from assigning high opacity to all locations, while the orientation smoothness term measures the differences between adjacent anchors along the double-angle orientation vector $d_s=[\cos 2\theta_s,\ \sin 2\theta_s]$. The product of neighboring opacities is used as a stop-gradient weight. This prevents the orientation regularization from driving opacity collapse through the weighting path. It also encourages orientation consistency in regions where adjacent primitives indicate visible rain streaks, while preserving orientation flexibility in low-confidence regions. In the following equations, the opacity values with superscripts (1) and (2) correspond to two neighboring anchors along axis $a$:
\begin{equation}
\mathcal{L}_{\mathrm{op}}=\frac{1}{5}\sum_{s=1}^{5}\left\langle\alpha_s\right\rangle,
\label{eq:opacity_loss}
\end{equation}
\begin{equation}
\begin{aligned}
\mathcal{L}_{\mathrm{ori}}={}&\frac{1}{5}\sum_{s=1}^{5}\frac{1}{|\{x,y\}|}\sum_{a\in\{x,y\}}\operatorname{mean}\Big(\left\|\Delta_a d_s\right\|_2^{2}\\
&\quad\cdot\operatorname{sg}\big(\alpha_{s,a}^{(1)}\alpha_{s,a}^{(2)}\big)\Big),
\end{aligned}
\label{eq:orientation_loss}
\end{equation}

\begin{figure*}[t]
    \centering
    \includegraphics[width=0.93\textwidth]{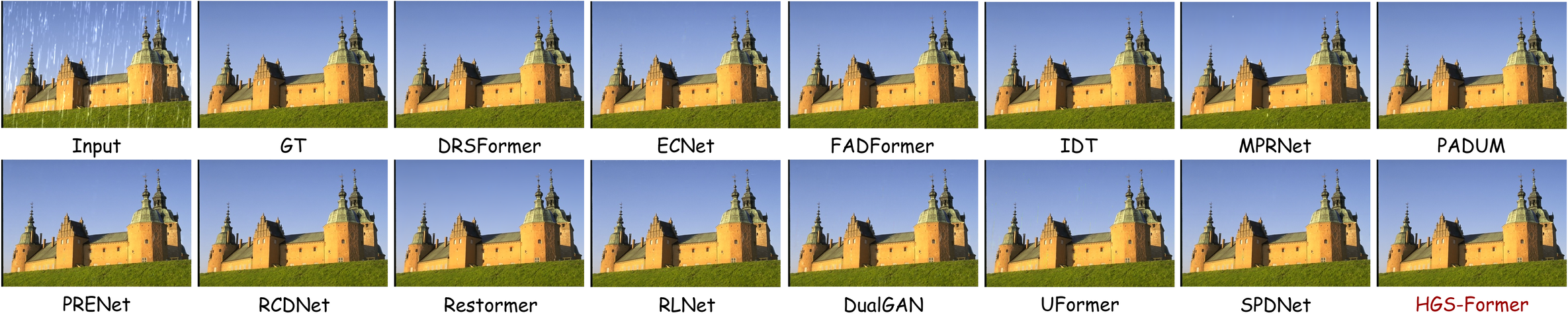}
    \caption{Visual comparison of HGS-Former with state-of-the-art deraining methods on the Rain200L dataset.}
    \label{fig:rain200l}
\end{figure*}

\begin{figure*}[t]
    \centering
    \includegraphics[width=0.93\textwidth]{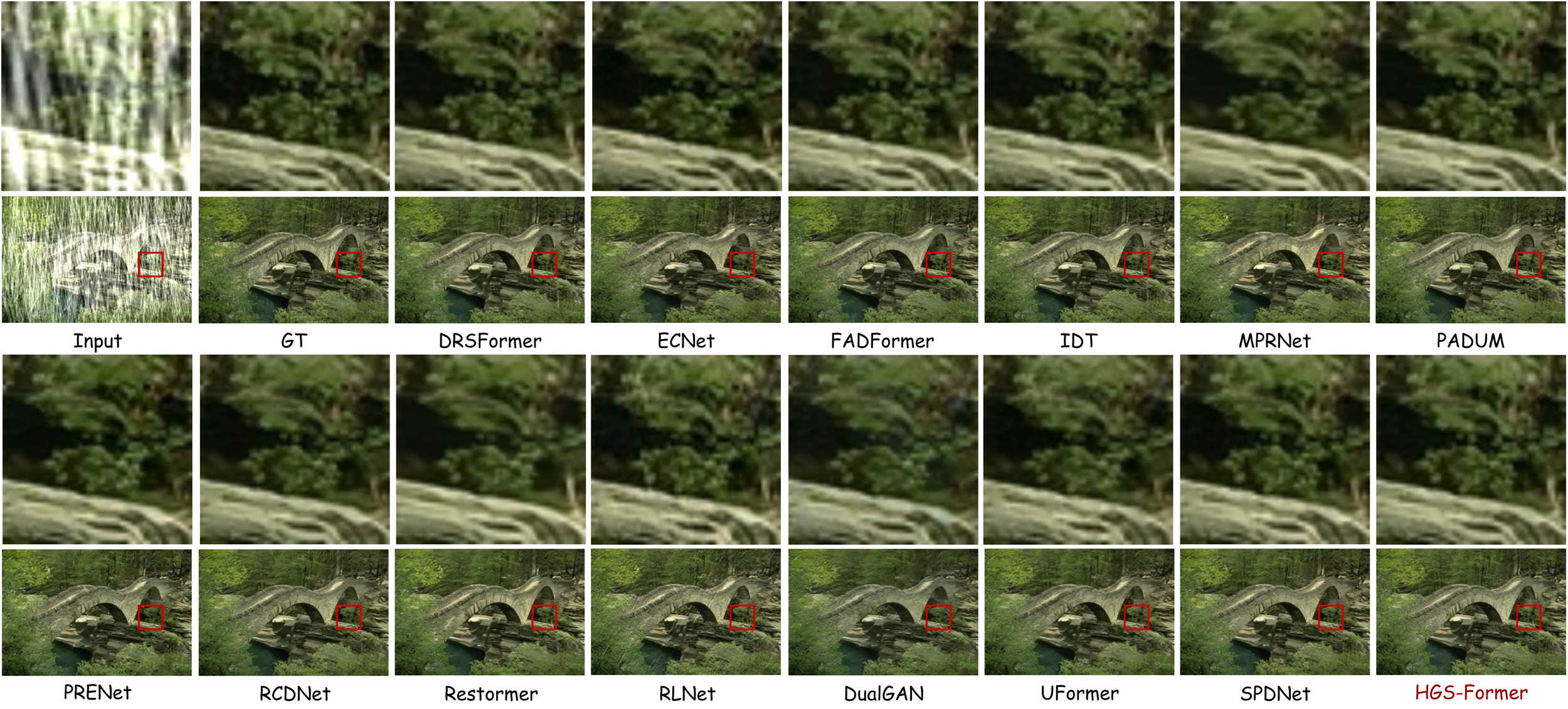}
    \caption{Comparison of fine details recovered by HGS-Former and state-of-the-art deraining methods on the Rain200H dataset. The regions highlighted by red boxes are enlarged for each method.}
    \label{fig:detail}
\end{figure*}

Let $t$ denote the number of completed parameter updates. We apply a linear warm-up schedule to the weights of the rain-layer and geometry-related losses. The overall training objective is defined as
\begin{equation}
\begin{aligned}
\mathcal{L}={}&\mathcal{L}_{\mathrm{ch}}+0.05\mathcal{L}_{\mathrm{mse}}+0.05\mathcal{L}_{\mathrm{ssim}}+0.01\mathcal{L}_{\mathrm{freq}}\\
&+\rho(t)\Big(0.25\mathcal{L}_{\mathrm{rain}}+0.10\mathcal{L}_{\mathrm{pyr}}+0.01\mathcal{L}_{\mathrm{con}}\\
&\quad+10^{-5}\mathcal{L}_{\mathrm{op}}+5\times10^{-4}\mathcal{L}_{\mathrm{ori}}\Big),\\
\rho(t)={}&\min\left\{1,(t+1)/2000\right\}.
\end{aligned}
\label{eq:total_loss}
\end{equation}

The warm-up period is set to 2000 effective parameter updates by default. The restoration losses remain active throughout training, while the rain-layer, pyramid, consistency, and two geometric regularization losses share the same warm-up coefficient.

\section{Experiments}

\subsection{Experimental Setup}
\label{sec:setup}

\noindent\textbf{Datasets.}
To evaluate deraining performance across different rain-streak patterns and rainfall intensities, we conduct experiments on four publicly available paired image deraining datasets: DDN~\cite{ref6}, DID~\cite{ref23}, Rain200H~\cite{ref22}, and Rain200L~\cite{ref22}. DDN contains synthetic rain streaks with diverse orientations and shapes, while DID covers different rain density levels. Rain200H and Rain200L mainly contain dense and sparse rain streaks, respectively, allowing us to evaluate restoration performance under different rain conditions. All quantitative comparisons use the paired rainy and clean images provided by each dataset.

\begin{table*}[t]
\centering
\renewcommand{\arraystretch}{0.90}
\caption{Quantitative comparison of deraining performance on the DDN and DID datasets. Red and blue indicate all entries achieving the best and second-best values for each metric, respectively.}
\label{tab:ddn_did}
\footnotesize
\setlength{\tabcolsep}{4pt}
\begin{tabular*}{0.8\textwidth}{@{\extracolsep{\fill}}l|cccccccc}
\toprule
\multirow{2}{*}{Method} & \multicolumn{2}{c}{PSNR$\uparrow$ (dB)} & \multicolumn{2}{c}{SSIM$\uparrow$} & \multicolumn{2}{c}{LPIPS$\downarrow$} & \multicolumn{2}{c}{NIQE$\downarrow$} \\
& DDN & DID & DDN & DID & DDN & DID & DDN & DID \\
\midrule
DRSformer~\cite{ref13}  & 32.56 & 33.66 & 0.936 & 0.928 & 0.0409 & \second{0.0631} & 3.325 & 3.762 \\
ECNet~\cite{ref64}      & 30.65 & 31.69 & 0.917 & 0.909 & 0.0531 & 0.0754 & 3.328 & 3.548 \\
FADformer~\cite{ref14}  & 30.71 & 32.97 & 0.895 & 0.924 & 0.0589 & 0.0660 & 3.927 & 3.837 \\
IDT~\cite{ref12}        & 32.12 & 33.27 & 0.933 & 0.926 & 0.0434 & 0.0657 & 3.336 & 3.749 \\
MPRNet~\cite{ref25}     & 32.11 & 31.33 & 0.930 & 0.891 & 0.0431 & 0.0808 & 3.258 & \second{3.490} \\
PADUM~\cite{ref31}      & 32.56 & \second{33.88} & 0.937 & \second{0.932} & 0.0426 & \best{0.0619} & 3.344 & 3.777 \\
PReNet~\cite{ref7}     & 29.55 & 31.52 & 0.907 & 0.905 & 0.0668 & 0.0878 & 3.440 & 3.674 \\
RCDNet~\cite{ref9}     & 30.97 & 32.41 & 0.915 & 0.910 & 0.0534 & 0.0847 & 3.466 & 3.790 \\
RLNet~\cite{ref65}      & 30.73 & 32.38 & 0.915 & 0.913 & 0.0566 & 0.0736 & \best{3.214} & 3.665 \\
Restormer~\cite{ref28}  & \second{32.59} & 31.56 & \second{0.938} & 0.899 & \best{0.0377} & 0.0739 & \second{3.226} & 3.554 \\
Uformer~\cite{ref27}    & 31.73 & 33.26 & 0.923 & 0.922 & 0.0512 & 0.0721 & 3.396 & 3.765 \\
DualGCN~\cite{ref10}    & 31.36 & 32.32 & 0.921 & 0.909 & 0.0513 & 0.0770 & 3.295 & 3.562 \\
SPDNet~\cite{ref26}     & 31.42 & 31.57 & 0.918 & 0.897 & 0.0509 & 0.0855 & 3.245 & 3.614 \\
SSID-KD~\cite{ref66}    & 30.53 & 32.31 & 0.914 & 0.917 & 0.0572 & 0.0729 & 3.455 & 3.652 \\
IDC-GAN~\cite{ref67}    & 28.09 & 26.73 & 0.872 & 0.814 & 0.0906 & 0.1525 & 3.392 & 3.513 \\
\midrule
\textbf{HGS-Former}     & \best{32.79} & \best{34.53} & \best{0.941} & \best{0.951} & \second{0.0391} & 0.0671 & \best{3.214} & \best{3.402} \\
\bottomrule
\end{tabular*}
\end{table*}

\begin{table*}[t]
\centering
\renewcommand{\arraystretch}{0.90}
\caption{Quantitative comparison of deraining performance on the Rain200L and Rain200H datasets. Red and blue indicate all entries achieving the best and second-best values for each metric, respectively.}
\label{tab:rain200}
\footnotesize
\setlength{\tabcolsep}{4pt}
\begin{tabular*}{0.8\textwidth}{@{\extracolsep{\fill}}l|cccccccc}
\toprule
\multirow{2}{*}{Method} & \multicolumn{2}{c}{PSNR$\uparrow$ (dB)} & \multicolumn{2}{c}{SSIM$\uparrow$} & \multicolumn{2}{c}{LPIPS$\downarrow$} & \multicolumn{2}{c}{NIQE$\downarrow$} \\
& Rain200L & Rain200H & Rain200L & Rain200H & Rain200L & Rain200H & Rain200L & Rain200H \\
\midrule
DRSformer~\cite{ref13}  & 39.94 & 30.81 & 0.988 & 0.922 & 0.0073 & 0.0639 & 3.198 & 3.592 \\
ECNet~\cite{ref64}      & 36.75 & 26.94 & 0.979 & 0.861 & 0.0133 & 0.1199 & 3.129 & 3.611 \\
FADformer~\cite{ref14}  & 40.30 & 31.07 & \second{0.989} & 0.924 & 0.0066 & \best{0.0590} & 3.186 & 3.582 \\
IDT~\cite{ref12}        & 39.48 & 30.77 & 0.987 & 0.925 & 0.0083 & 0.0653 & 3.197 & 3.670 \\
MPRNet~\cite{ref25}     & 34.24 & 27.62 & 0.956 & 0.868 & 0.0685 & 0.1380 & 3.783 & 4.331 \\
PADUM~\cite{ref31}      & \second{40.95} & \second{31.49} & \best{0.991} & \second{0.932} & \best{0.0057} & 0.0619 & 3.198 & 3.725 \\
PReNet~\cite{ref7}     & 35.50 & 26.80 & 0.975 & 0.868 & 0.0178 & 0.1214 & 3.164 & 3.843 \\
RCDNet~\cite{ref9}     & 38.75 & 28.84 & 0.985 & 0.887 & 0.0099 & 0.0963 & 3.192 & 3.644 \\
RLNet~\cite{ref65}      & 36.56 & 27.67 & 0.976 & 0.870 & 0.0196 & 0.1068 & 3.160 & 3.497 \\
Restormer~\cite{ref28}  & 36.62 & 27.93 & 0.973 & 0.880 & 0.0392 & 0.1238 & 3.591 & 4.257 \\
Uformer~\cite{ref27}    & 35.44 & 26.91 & 0.970 & 0.838 & 0.0215 & 0.1524 & 3.139 & 3.804 \\
DualGCN~\cite{ref10}    & 36.24 & 25.93 & 0.977 & 0.822 & 0.0153 & 0.1747 & 3.134 & 3.870 \\
SPDNet~\cite{ref26}     & 38.02 & 29.71 & 0.981 & 0.903 & 0.0116 & 0.0757 & 3.153 & \second{3.482} \\
SSID-KD~\cite{ref66}    & 37.05 & 28.07 & 0.979 & 0.886 & 0.0126 & 0.0893 & \best{3.117} & 3.503 \\
IDC-GAN~\cite{ref67}    & 32.88 & 22.12 & 0.959 & 0.785 & 0.0351 & 0.1784 & 3.220 & 4.396 \\
\midrule
\textbf{HGS-Former}     & \best{42.04} & \best{33.08} & \best{0.991} & \best{0.952} & \second{0.0065} & \second{0.0615} & \second{3.127} & \best{3.370} \\
\bottomrule
\end{tabular*}
\end{table*}

\noindent\textbf{Implementation Details.}
The proposed method is implemented in PyTorch, with training and evaluation performed on a single NVIDIA RTX 3090 GPU. Input RGB images are normalized to $[0,1]$. During training, random cropping and horizontal flipping are applied consistently to each rainy--clean image pair. The network adopts a five-stage architecture with channel widths of 32, 64, 128, 64, and 32. The five stages contain 4, 8, 10, 8, and 4 FAD blocks, respectively. We employ AdamW as the optimizer, with a learning-rate warm-up followed by cosine decay. Gradient clipping and an exponential moving average of model parameters are also used to stabilize training. During inference, input images are padded so that their height and width are divisible by 4, and the restored outputs are cropped to their original dimensions.

\noindent\textbf{Evaluation Metrics.}
We evaluate deraining performance using four metrics: peak signal-to-noise ratio (PSNR), structural similarity index (SSIM), learned perceptual image patch similarity (LPIPS), and natural image quality evaluator (NIQE). PSNR measures reconstruction accuracy based on pixel-wise errors between the restored and reference images, while SSIM evaluates image similarity in terms of luminance, contrast, and structure. Higher values indicate better performance for both metrics. LPIPS measures perceptual distance using deep features extracted by a neural network, capturing differences in visual characteristics between the restored and reference images. Lower LPIPS values indicate better perceptual similarity. Unlike the other metrics, NIQE assesses image naturalness without requiring a reference image by measuring deviations from natural scene statistics. Lower NIQE values generally indicate better image quality. Together, these metrics provide a comprehensive assessment of rain-streak removal and scene detail restoration.

\subsection{Qualitative Evaluation}

To assess the performance of HGS-Former, we conduct quantitative comparisons with 15 representative deraining methods~\cite{ref7,ref9,ref10,ref12,ref13,ref14,ref25,ref26,ref27,ref28,ref31,ref64,ref65,ref66,ref67} on the four benchmark datasets, among which 13 methods are further compared visually. The compared methods are listed in Tables~\ref{tab:ddn_did} and~\ref{tab:rain200}, and Figs.~\ref{fig:ddn}--\ref{fig:rain200l} present the corresponding qualitative results.

Fig.~\ref{fig:ddn} shows the deraining results on the DDN dataset. Although PReNet and RCDNet remove most rain streaks, the restored road textures appear slightly oversmoothed. Uformer leaves noticeable residual rain streaks, while DRSformer and PADUM achieve better overall restoration but still show discrepancies in fine details relative to the ground truth. In contrast, our method effectively suppresses rain streaks while better preserving scene details. In particular, it preserves vehicle contours, road markings, and pavement textures in high-contrast regions around the vehicle.

Fig.~\ref{fig:did} compares the deraining results for a bus scene from the DID dataset. MPRNet leaves residual rain streaks around the background buildings and the bus, while ECNet and Restormer produce slightly blurred local edges. DRSformer and PADUM produce clearer restorations overall. In comparison, our method effectively balances rain-streak removal and structural preservation, recovering sharper window boundaries, vehicle markings, and building edges while maintaining the natural colors of the bus.

Fig.~\ref{fig:rain200h} shows the deraining results for heavy-rain scenes from the Rain200H dataset. Oblique rain streaks remain visible in the results of Uformer, while PReNet and RCDNet lose some fine details in vegetation and distant background regions. DRSformer and PADUM remove rain streaks effectively. In comparison, our method effectively suppresses dense rain streaks while better preserving leaf textures, human figures, and vehicle edges, thereby reducing the loss of high-frequency details during restoration.

Fig.~\ref{fig:rain200l} illustrates the deraining results for sparse-rain scenes from the Rain200L dataset. DRSformer and PADUM recover the main building structures well, whereas PReNet and RCDNet produce slightly oversmoothed details in local regions, such as rooftops and spires. Our method further removes fine rain streaks from the sky while preserving building contours, wall colors, and the boundaries of grassy areas, maintaining texture integrity and overall visual consistency.

Fig.~\ref{fig:detail} further presents a comparison of local details in a stone bridge scene from Rain200H. RCDNet and Restormer produce slightly blurred textures on the bridge surface and less distinct layers in the tree canopy, while several other methods also show limited recovery of fine details in the background vegetation. In contrast, our method effectively removes occluding rain streaks while better preserving the bridge surface textures and structural details of the background vegetation. As a result, the restored details more closely match the rain-free reference image.

\subsection{Quantitative Evaluation}

Tables~\ref{tab:ddn_did} and~\ref{tab:rain200} summarize the quantitative results for the four benchmark datasets. Table~\ref{tab:ddn_did} presents the results on DDN and DID. Our method achieves PSNR values of 32.79~dB and 34.53~dB, outperforming the second-best methods by 0.20~dB and 0.65~dB, respectively. It also achieves the highest SSIM values of 0.941 and 0.951 on the two datasets, demonstrating its advantages in pixel-level reconstruction accuracy and structural preservation. On DID, our method obtains the best NIQE score of 3.402. On DDN, its NIQE score of 3.214 ties for the best result, while LPIPS ranks second. However, the LPIPS score on DID does not achieve the best result, suggesting that perceptual similarity on this dataset could be further improved.

\begin{table}[t]
\centering
\renewcommand{\arraystretch}{0.90}
\caption{Computational efficiency comparison of state-of-the-art methods and the proposed HGS-Former under fixed input resolutions.}
\label{tab:efficiency}
\footnotesize
\setlength{\tabcolsep}{3pt}
\begin{tabular*}{\columnwidth}{@{\extracolsep{\fill}}lcccccc}
\toprule
Method & Input & Params$\downarrow$ & MACs$\downarrow$ & Time$\downarrow$ & FPS$\uparrow$ \\
& & (M) & (G) & (ms) & \\
\midrule
DRSformer~\cite{ref13} & $256^2$ & 33.655 & 242.98 & 106.21{\scriptsize$\pm$}4.91 & 9.4 \\
ECNet~\cite{ref64}     & $256^2$ & 2.461 & 15.74 & 4.02{\scriptsize$\pm$}0.09 & 248.7 \\
FADformer~\cite{ref14} & $256^2$ & 7.436 & 47.53 & 67.50{\scriptsize$\pm$}3.17 & 14.8 \\
IDT~\cite{ref12}       & $128^2$ & 16.416 & 15.51 & 27.75{\scriptsize$\pm$}3.69 & 36.0 \\
MPRNet~\cite{ref25}    & $256^2$ & 3.637 & 140.98 & 23.11{\scriptsize$\pm$}2.50 & 43.3 \\
PADUM~\cite{ref31}     & $256^2$ & 10.677 & 134.19 & 100.76{\scriptsize$\pm$}9.87 & 9.9 \\
PReNet~\cite{ref7}    & $256^2$ & 0.150 & 59.00 & 8.98{\scriptsize$\pm$}0.98 & 111.4 \\
RCDNet~\cite{ref9}    & $256^2$ & 3.166 & 209.35 & 39.98{\scriptsize$\pm$}0.79 & 25.0 \\
RLNet~\cite{ref65}     & $256^2$ & 5.822 & 68.44 & 32.19{\scriptsize$\pm$}3.83 & 31.1 \\
Restormer~\cite{ref28} & $256^2$ & 26.127 & 154.88 & 61.98{\scriptsize$\pm$}2.02 & 16.1 \\
Uformer~\cite{ref27}   & $256^2$ & 50.881 & 86.57 & 34.82{\scriptsize$\pm$}0.49 & 28.7 \\
DualGCN~\cite{ref10}   & $256^2$ & 2.731 & 180.06 & 52.20{\scriptsize$\pm$}0.05 & 19.2 \\
SPDNet~\cite{ref26}    & $256^2$ & 2.982 & 89.29 & 37.03{\scriptsize$\pm$}5.29 & 27.0 \\
SSID-KD~\cite{ref66}   & $256^2$ & 4.434 & 257.26 & 69.61{\scriptsize$\pm$}2.26 & 14.4 \\
IDC-GAN~\cite{ref67}   & $256^2$ & 0.264 & 17.18 & 1.35{\scriptsize$\pm$}0.01 & 739.5 \\
\midrule
\textbf{HGS-Former}    & $256^2$ & 8.313 & 65.372 & 98.65{\scriptsize$\pm$}1.63 & 10.1 \\
\bottomrule
\end{tabular*}
\par\vspace{2pt}
{\scriptsize IDT is evaluated at $128\times128$ following its original configuration.}
\end{table}

Table~\ref{tab:rain200} reports the quantitative results on Rain200L and Rain200H. Our method achieves PSNR values of 42.04~dB and 33.08~dB, surpassing the second-best methods by 1.09~dB and 1.59~dB, respectively. It also obtains NIQE scores of 3.127 and 3.370, which rank second and first on the two datasets, respectively. On Rain200H, our method achieves the highest SSIM of 0.952, while its SSIM of 0.991 on Rain200L matches that of PADUM. The LPIPS scores of our method rank second on both datasets. Overall, these results indicate that HGS-Former performs well across different rain intensities. In particular, it effectively balances reconstruction accuracy, structural fidelity, and visual naturalness in scenes with dense rain streaks.

To further evaluate the computational efficiency of HGS-Former, Table~\ref{tab:efficiency} compares the number of parameters, computational cost, and inference speed of different methods. For an input resolution of $256\times256$, HGS-Former has 8.313~M parameters and requires 65.372~G MACs, both substantially lower than those of DRSformer and PADUM. Its inference time is 98.65~ms, with a processing speed of 10.1~FPS. Together with the preceding quantitative results, these findings demonstrate that HGS-Former achieves high deraining accuracy while maintaining a relatively compact model size and lower computational cost. Nevertheless, there is still room for further improvement in inference speed.

\begin{table}[t]
\centering
\renewcommand{\arraystretch}{0.90}
\caption{Ablation study of the overall network components. Red and blue indicate all entries achieving the best and second-best values for each metric, respectively.}
\label{tab:module_ablation}
\resizebox{0.94\columnwidth}{!}{
\begin{tabular}{lcccc}
\toprule
Variant & PSNR$\uparrow$ (dB) & SSIM$\uparrow$ & LPIPS$\downarrow$ & NIQE$\downarrow$ \\
\midrule
FAD-only backbone & 40.12 & 0.979 & 0.0082 & 3.217 \\
+ 2D Gaussian splatting & 41.50 & \second{0.990} & 0.0072 & 3.171 \\
+ Bidirectional GTT & 41.74 & \second{0.990} & 0.0068 & 3.153 \\
+ Hodge filtering & \second{41.88} & \best{0.991} & \second{0.0066} & \second{3.137} \\
\textbf{Full HGS-Former} & \best{42.04} & \best{0.991} & \best{0.0065} & \best{3.127} \\
\bottomrule
\end{tabular}}
\end{table}

\begin{table}[t]
\centering
\renewcommand{\arraystretch}{0.90}
\caption{Ablation study of 2D Gaussian parameterization and rendering. Red and blue indicate all entries achieving the best and second-best values for each metric, respectively.}
\label{tab:gaussian_ablation}
\resizebox{0.94\columnwidth}{!}{
\begin{tabular}{lcccc}
\toprule
Variant & PSNR$\uparrow$ (dB) & SSIM$\uparrow$ & LPIPS$\downarrow$ & NIQE$\downarrow$ \\
\midrule
Isotropic Gaussians & 41.71 & \second{0.990} & 0.0070 & 3.159 \\
Fixed vertical orientation & 41.64 & \second{0.990} & 0.0071 & 3.169 \\
Fixed opacity (alpha = 0.5) & 41.85 & \second{0.990} & 0.0068 & 3.144 \\
Window-local splatting & \second{41.97} & \best{0.991} & \second{0.0066} & \second{3.133} \\
\textbf{Full HGS-Former} & \best{42.04} & \best{0.991} & \best{0.0065} & \best{3.127} \\
\bottomrule
\end{tabular}}
\end{table}

\subsection{Ablation Study}

To investigate the contributions of explicit rain-streak representation, higher-order topological relationships, and spatial--frequency restoration in HGS-Former, we conduct five controlled ablation studies on the Rain200L dataset.

\noindent\textbf{1) Contributions of Individual Modules.}
To evaluate the cumulative contributions of the proposed components, we establish a baseline network containing only the five-stage FAD backbone. We then progressively incorporate 2D Gaussian Splatting (2DGS), bidirectional triangle updates (GTT), Hodge filtering, and pixel-wise Multi-Scale Rain Fusion (MSRF). The baseline does not generate an explicit rain layer and instead reconstructs the clean image directly through the signed residual correction branch. All variants are trained independently.

As shown in Table~\ref{tab:module_ablation}, progressively incorporating 2DGS, GTT, Hodge filtering, and MSRF improves PSNR from 40.12~dB to 42.04~dB and SSIM from 0.979 to 0.991, while reducing LPIPS from 0.0082 to 0.0065 and NIQE from 3.217 to 3.127. Overall, the full model improves all four evaluation metrics relative to the baseline, suggesting that the incorporated components provide complementary benefits.

\noindent\textbf{2) 2D Gaussian Parameterization and Rendering.}
To investigate the effects of 2D Gaussian parameterization and rendering, we consider four variants: replacing anisotropic covariance with its isotropic counterpart, fixing the orientation to the vertical direction, setting the opacity to 0.5, and restricting Gaussian splatting to each primitive's own $4\times4$ window. The GTT, Hodge filtering, and FAD configurations remain unchanged across all variants. These controlled modifications isolate the effects of geometric flexibility and continuous rendering across window boundaries.

Table~\ref{tab:gaussian_ablation} reports PSNR values of 41.71, 41.64, 41.85, and 41.97~dB for the isotropic Gaussian, fixed orientation, fixed opacity, and window-local splatting variants, respectively, all lower than the 42.04~dB achieved by the full model. The performance reductions indicate that adaptive geometric parameterization and cross-window rendering contribute to improved deraining accuracy.

\begin{table}[t]
\centering
\renewcommand{\arraystretch}{0.90}
\caption{Ablation study of triangle interactions and Hodge filtering. Red and blue indicate all entries achieving the best and second-best values for each metric, respectively.}
\label{tab:hodge_ablation}
\resizebox{0.94\columnwidth}{!}{
\begin{tabular}{lcccc}
\toprule
Variant & PSNR$\uparrow$ (dB) & SSIM$\uparrow$ & LPIPS$\downarrow$ & NIQE$\downarrow$ \\
\midrule
Pairwise attention only & 41.72 & 0.989 & 0.0068 & 3.154 \\
Triangle only (w/o Hodge) & 41.90 & \second{0.990} & 0.0067 & 3.142 \\
w/o Outgoing triangle & 41.96 & \best{0.991} & \second{0.0066} & \second{3.133} \\
w/o Incoming triangle & 41.95 & \best{0.991} & 0.0067 & 3.136 \\
Exact only (w/o Coexact) & \second{41.98} & \best{0.991} & \best{0.0065} & 3.134 \\
Coexact only (w/o Exact) & 41.94 & \best{0.991} & \second{0.0066} & 3.139 \\
\textbf{Full HGS-Former} & \best{42.04} & \best{0.991} & \best{0.0065} & \best{3.127} \\
\bottomrule
\end{tabular}}
\end{table}

\begin{table}[t]
\centering
\renewcommand{\arraystretch}{0.90}
\caption{Ablation study of spatial--frequency collaboration and prior gating. Red and blue indicate all entries achieving the best and second-best values for each metric, respectively.}
\label{tab:fad_ablation}
\resizebox{0.94\columnwidth}{!}{
\begin{tabular}{lcccc}
\toprule
Variant & PSNR$\uparrow$ (dB) & SSIM$\uparrow$ & LPIPS$\downarrow$ & NIQE$\downarrow$ \\
\midrule
w/o FourierUnit & 41.31 & 0.989 & 0.0075 & 3.198 \\
w/o Direct local path & 41.65 & \second{0.990} & 0.0071 & 3.164 \\
w/o Gaussian Q/K/V gate & 41.92 & \second{0.990} & \second{0.0066} & 3.135 \\
w/o Prior-gated FFN & \second{41.95} & \best{0.991} & \best{0.0065} & \second{3.128} \\
w/o Both prior gates & 41.78 & \best{0.991} & 0.0069 & 3.152 \\
\textbf{Full HGS-Former} & \best{42.04} & \best{0.991} & \best{0.0065} & \best{3.127} \\
\bottomrule
\end{tabular}}
\end{table}

\begin{table}[t]
\centering
\renewcommand{\arraystretch}{0.90}
\caption{Ablation study of multi-scale fusion and joint supervision. Red and blue indicate all entries achieving the best and second-best values for each metric, respectively.}
\label{tab:fusion_ablation}
\resizebox{0.94\columnwidth}{!}{
\begin{tabular}{lcccc}
\toprule
Variant & PSNR$\uparrow$ (dB) & SSIM$\uparrow$ & LPIPS$\downarrow$ & NIQE$\downarrow$ \\
\midrule
Last-stage rain only & 41.87 & \second{0.990} & 0.0068 & 3.143 \\
Uniform five-scale average & \second{41.98} & 0.989 & 0.0066 & 3.138 \\
w/o Signed correction & 37.46 & 0.952 & 0.0183 & 3.607 \\
w/o $\mathcal{L}_{\mathrm{rain}}$ & 41.68 & \second{0.990} & \best{0.0061} & 3.214 \\
w/o $\mathcal{L}_{\mathrm{pyr}}$ & 41.74 & \second{0.990} & 0.0069 & 3.162 \\
w/o $\mathcal{L}_{\mathrm{con}}$ & 41.85 & 0.987 & 0.0067 & 3.131 \\
w/o $\mathcal{L}_{\mathrm{op}}$ and $\mathcal{L}_{\mathrm{ori}}$ & 41.97 & \second{0.990} & 0.0067 & \second{3.129} \\
\textbf{Full HGS-Former} & \best{42.04} & \best{0.991} & \second{0.0065} & \best{3.127} \\
\bottomrule
\end{tabular}}
\end{table}

\noindent\textbf{3) Triangle Interactions and Hodge Filtering.}
To evaluate the contributions of higher-order relationships and edge-flow decomposition within the simplicial complex, we consider several variants: using only pairwise attention, using bidirectional triangle interactions without Hodge filtering, removing either the outgoing or incoming triangle update, and retaining only the exact or coexact component. All experiments use the same $4\times4$ primitive grid containing 33 fixed edges and 18 triangular faces, so that the comparisons isolate the effects of different relational modeling mechanisms.

Table~\ref{tab:hodge_ablation} summarizes the effects of different triangle interaction and Hodge filtering configurations. Pairwise attention alone and bidirectional triangle interactions without Hodge filtering achieve PSNR values of 41.72~dB and 41.90~dB, respectively. Removing the outgoing and incoming triangle updates yields PSNR values of 41.96~dB and 41.95~dB, while retaining only the exact and coexact components results in 41.98~dB and 41.94~dB, respectively. All variants achieve lower PSNR values than the full model, which reaches 42.04~dB. The consistent PSNR reductions highlight the complementary roles of higher-order triangle interactions and Hodge-based edge-flow components.

\noindent\textbf{4) Spatial--Frequency Collaboration and Prior Gating.}
To investigate the contributions of local convolution, frequency-domain modeling, and rain-layer modulation within the FAD block, we consider five variants: removing the FourierUnit, removing the direct addition of local features in the mixer, disabling Gaussian-guided modulation of $Q$, $K$, and $V$ in GGCA, disabling prior gating in the FFN, and disabling both prior-gating mechanisms. All other network configurations and loss terms remain unchanged, allowing us to evaluate the complementary effects of spatial--frequency feature interactions and explicit rain-layer priors.

Table~\ref{tab:fad_ablation} reports that removing the FourierUnit or the direct addition of local features reduces PSNR to 41.31~dB and 41.65~dB, respectively. Disabling Gaussian-guided modulation in GGCA or prior gating in the FFN yields PSNR values of 41.92~dB and 41.95~dB, respectively. When both prior-gating mechanisms are disabled, PSNR drops to 41.78~dB. By comparison, the full model reaches 42.04~dB, exceeding the PSNR of every ablated variant. These comparisons highlight the contributions of frequency-domain modeling, local spatial features, and Gaussian-guided prior modulation to deraining performance.

\noindent\textbf{5) Multi-Scale Fusion and Joint Supervision.}
To investigate the contributions of multi-scale rain-layer estimation and joint supervision, we compare the proposed Softmax-based fusion with two alternatives: using only the final-stage rain layer and uniformly averaging the rain layers from all five stages. We also assess the effects of removing the signed residual correction branch and individually disabling the full-resolution rain-layer loss $\mathcal{L}_{\mathrm{rain}}$, pyramid supervision $\mathcal{L}_{\mathrm{pyr}}$, cross-scale consistency loss $\mathcal{L}_{\mathrm{con}}$, and opacity and orientation regularization. All variants share the same backbone architecture, with the remaining loss weights kept unchanged.

Table~\ref{tab:fusion_ablation} shows that using only the final-stage rain layer or uniform five-scale averaging yields PSNR values of 41.87~dB and 41.98~dB, respectively. Removing the signed residual correction branch causes a substantial performance drop, with PSNR falling to 37.46~dB. Omitting the rain-layer loss, pyramid supervision, or cross-scale consistency loss results in PSNR values of 41.68~dB, 41.74~dB, and 41.85~dB, respectively. These performance reductions highlight the contributions of adaptive multi-scale fusion, signed residual correction, and joint supervision to deraining accuracy.

\section{Conclusion}

In this paper, we proposed HGS-Former, a single-image deraining framework that integrates Hodge-filtered simplicial complex reasoning with 2D Gaussian splatting. To address the challenges of representing complex rain-streak geometry and modeling higher-order spatial relationships, we introduced multi-scale anisotropic Gaussian primitives to explicitly characterize the geometric and appearance properties of rain streaks. Differentiable splatting then produces rain-layer priors from these primitives. We further combined bidirectional triangle interactions with Hodge decomposition to capture higher-order topological relationships among Gaussian primitives, enhancing the modeling of rain-streak structures. Based on these priors, we developed a Gaussian-guided restoration network that jointly models frequency- and spatial-domain features and integrates adaptive multi-scale rain-layer fusion and signed residual correction to effectively remove rain streaks while preserving background details. Experiments on four public benchmark datasets demonstrated strong reconstruction accuracy and structural preservation, together with competitive perceptual quality. Ablation studies further support the contributions of the proposed components to reconstruction accuracy. Future work will focus on lightweight model design and improving the generalization capability of HGS-Former under complex real-world rain conditions.

\vspace{-30pt}
\begin{IEEEbiography}[{\includegraphics[width=1in,height=1.25in,clip,keepaspectratio]{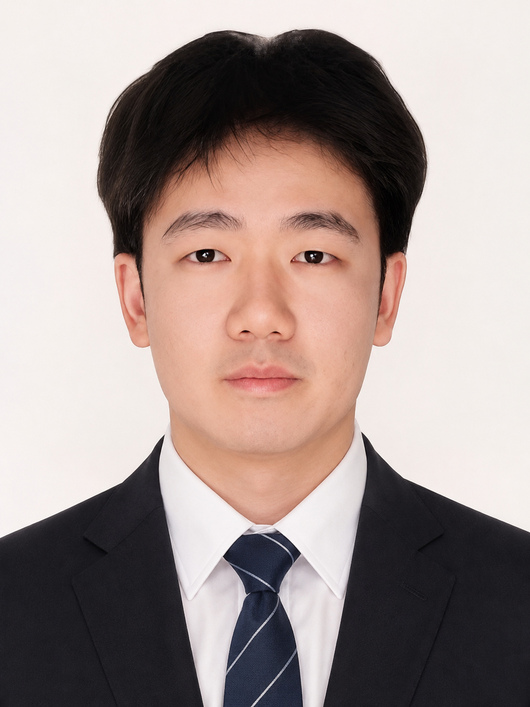}}]{Yuhan Chen}
received his master's degree in 2024 from the College of Mechanical Engineering at Chongqing University of Technology. He is currently pursuing the Ph.D. degree in College of Mechanical and Vehicle Engineering at Chongqing University, China. His research interests include deep learning, low-level vision, and Gaussian splatting.
\end{IEEEbiography}
\vspace{-30pt}

\begin{IEEEbiography}[{\includegraphics[width=1in,height=1.25in,clip,keepaspectratio]{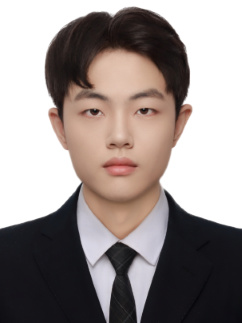}}]{Wenxuan Yu}
received the B.E. degree majoring in Mechanical Design, Manufacturing, and Automation at Chongqing University in 2025. He is currently pursuing the M.E. degree in Mechanical Engineering at Chongqing University, Chongqing, China. His research interests include computer vision, Gaussian splatting, and deep learning.
\end{IEEEbiography}
\vspace{-30pt}

\begin{IEEEbiography}[{\includegraphics[width=1in,height=1.25in,clip,keepaspectratio]{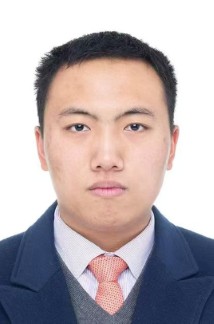}}]{Kunyang Huang}
is currently a master's degree student at Carnegie Mellon University. He previously interned at the Chongqing Institute of the Chinese Academy of Sciences and was a research intern at the Changan Automobile Research Institute. His research interests include autonomous driving perception and deep learning methods.
\end{IEEEbiography}
\vspace{-30pt}

\begin{IEEEbiography}[{\includegraphics[width=1in,height=1.25in,clip,keepaspectratio]{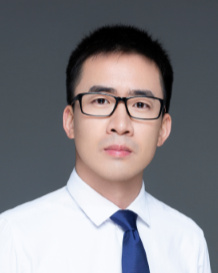}}]{Guofa Li}
received the Ph.D. degree in Mechanical Engineering from Tsinghua University, China, in 2016. He is currently a Professor with Chongqing University, China. His research interests include environment perception, driver behavior analysis, and smart decision-making based on artificial intelligence technologies in autonomous vehicles and intelligent transportation systems. He serves as the Associate Editor for IEEE Transactions on Intelligent Transportation Systems, IEEE Transactions on Affective Computing, and IEEE Sensors Journal.
\end{IEEEbiography}

\vspace{-30pt}
\begin{IEEEbiography}[{\includegraphics[width=1in,height=1.25in,clip,keepaspectratio]{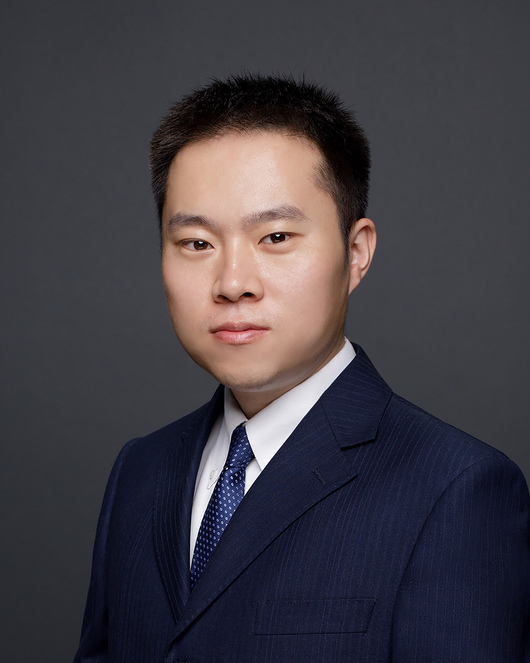}}]{Wenbo Chu}
received the B.S. degree in automotive engineering from Tsinghua University, Beijing, China, in 2008, the M.S. degree in automotive engineering from RWTH Aachen, Germany, and the Ph.D. degree in mechanical engineering from Tsinghua University, in 2014. He is with the Western China Science City Innovation Center of Intelligent and Connected Vehicles (Chongqing) Co., Ltd., Chongqing, China; the National Innovation Center of Intelligent and Connected Vehicles, Beijing, China; the Engineering Research Center of Mechanical Testing Tech. and Equip. Ministry of Education, Chongqing University of Technology, Chongqing, China.
\end{IEEEbiography}

\vfill

\end{document}